\pdfoutput=1
\documentclass[11pt]{article}

\usepackage[preprint]{acl}

\usepackage{times}
\usepackage{latexsym}
\usepackage[T1]{fontenc}
\usepackage[utf8]{inputenc}
\usepackage{microtype}
\usepackage{inconsolata}
\usepackage{graphicx}
\usepackage{amsmath,amssymb}
\usepackage{booktabs}
\usepackage{multirow}
\usepackage{placeins}
\usepackage{float}
\title{How Language Structure Shapes Cross-Lingual Model Merging}

\author{William Lane \\
  Laneguage \\
  \texttt{will@laneguage.com}}

\begin{document}
\maketitle

\begin{abstract}
Weight-space model merging transfers reasoning from English into underrepresented languages without joint retraining, yet succeeds unevenly across languages and architectures. Across 30 languages spanning 15 families and 15 scripts, three dense model families, and two training objectives, we show that cross-lingual parameter interference obeys a \textbf{Tripartite Depth Law}: middle layers preserve positively aligned reasoning circuits in all 30 languages, while early and late layers diverge. At scale, this divergence is governed by a base model's pretrained activation alignment to English and its subword entropy rather than static URIEL typological distances. We also uncover an orthogonal norm-dominance failure mode in which language updates silently outweigh task updates even under matched budgets. Across 22 pairwise MGSM evaluations and simultaneous multi-language merges, one-line per-matrix norm capping (\textbf{SCE-Norm}) beats all eight 2023--2025 baselines---including DELLA, TSV-Merge, and Iso-C---reaching 51.38\% pairwise and 58.39\% in multi-language merges. Adding soft tripartite protection (\textbf{Diag-SCE-Norm}) leads across multilingual backbones at 59.58\% and proves strictly required to halt English code-switching on fragmented scripts.
\end{abstract}

\section{Introduction}
\label{sec:intro}

Extending the reasoning capabilities of large language models (LLMs) beyond English remains difficult when task data exist primarily in English and joint multilingual retraining is costly. \emph{Weight-space model merging} offers a lightweight alternative \citep{wortsman2022soups,ilharco2023editing}: from a shared base model $\theta_{\text{base}}$, one trains an English \emph{task expert} and a target-language \emph{language expert} independently, extracts each \emph{task vector} $\Delta\theta = \theta_{\text{ft}} - \theta_{\text{base}}$, and combines them directly in parameter space without further training.

In practice, however, combining an English reasoning vector with a target-language vector yields sharply uneven outcomes, and recent studies point in opposite directions. \citet{bandarkar2025iclr} and \citet{bandarkar2025layerswap} found that \emph{Layer Swapping}---keeping middle layers from the English task expert while substituting outer layers from the language expert---often outperforms uniform merging on multilingual math. Conversely, \citet{gain2026mtmerging} documented severe collapse when merging multilingual translation experts, tracing failures to incompatible geometry in the upper layers.

Why does merging preserve accuracy on Mandarin yet drop over 30 points on Bengali? Why does Layer Swapping thrive on \texttt{Qwen3-8B} yet lose 7.5 points on \texttt{IBM Granite-4.2-8B}? And why does variance-weighted merging (SCE; \citealp{wan2024sce}) excel with Wikipedia language experts yet collapse by 18 points on Mandarin with instruction-tuned Aya experts? Existing work treats languages as opaque benchmark labels, leaving the linguistic causes of weight-space interference poorly understood.

\begin{figure*}[t]
\centering
\includegraphics[width=0.80\textwidth]{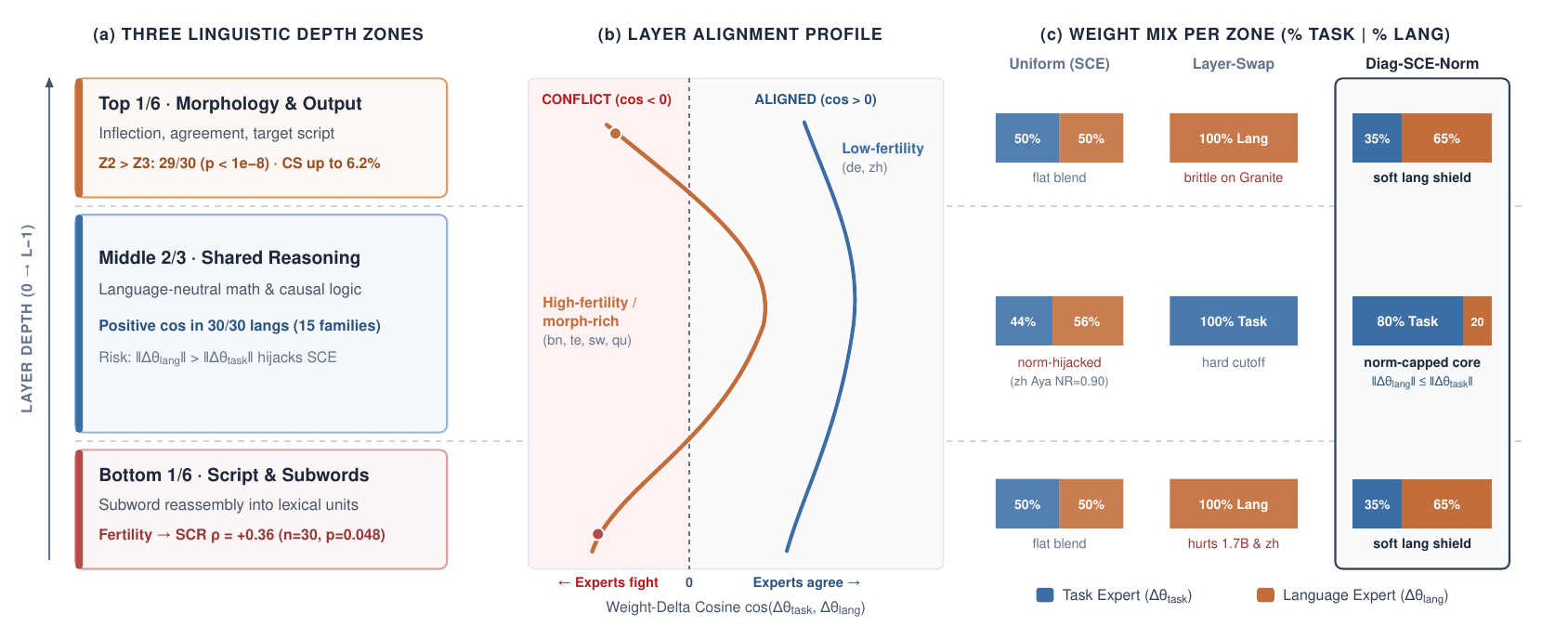}
\caption{Conceptual overview of the \textbf{Tripartite Depth Law}. \textbf{(a)~Three Zones:} Input (Layer~0) to output (Layer~$L-1$) splits into bottom-sixth \emph{Script \& Subwords}, middle two-thirds \emph{Shared Reasoning}, and top-sixth \emph{Morphology \& Output}. \textbf{(b)~Layer Alignment:} Vertical cosine $\cos(\Delta\theta_{\text{task}}, \Delta\theta_{\text{lang}})$; left of zero indicates conflict. Low-fertility targets (\texttt{de, zh}, blue) stay aligned; fragmented targets (\texttt{bn, te, sw, qu}, orange) conflict at both ends yet agree in the middle. \textbf{(c)~Zone Weight Mix:} \texttt{SCE} suffers middle-layer norm hijacking ($44\%/56\%$ on \texttt{zh} Aya), hard \texttt{Layer-Swap} breaks on \texttt{Granite-4.2-8B}, while \texttt{Diag-SCE-Norm} softly shields outer zones ($35\%/65\%$) and caps $\|\Delta\theta_{\text{lang}}\|$ to protect the middle core ($80\%/20\%$).}
\label{fig:tripartite_concept}
\end{figure*}

To see why language structure matters inside a transformer's weights, consider how subword tokenizers \citep{sennrich2016bpe} interact with morphologically complex words. In Quechua, an agglutinative Andean language whose nominal paradigms average nearly 179 inflected cells in UniMorph 4.0 \citep{batsuren2022unimorph}, a single inflected noun packs multiple grammatical morphemes onto one stem (glossed following the Leipzig Glossing Rules; \citealp{comrie2015leipzig}):

\vspace{4pt}
\noindent\begin{tabular}{@{}l@{\hspace{0.8em}}l@{}}
(1) & \textit{wasi-y-kuna-pi} \\
    & house-\textsc{1sg.poss}-\textsc{pl}-\textsc{loc} \\
    & `in my houses'
\end{tabular}
\vspace{4pt}

\noindent When an English-dominant subword tokenizer encounters such words---or non-Latin scripts with scarce vocabulary coverage like Bengali and Telugu---it slices stems and affixes into many short pieces \citep{rust2021tokenizer,petrov2023tokenizers}. Under the Qwen3 tokenizer, an inflected Telugu word splits into an average of 15.5 subwords, more than five tokens longer than its bare dictionary lemma. A target-language expert must therefore rewrite early transformer layers substantially to reassemble fragmented subwords into lexical units, and reshape upper layers to generate properly inflected target-script forms. An English reasoning expert makes very different updates at both ends of the network.

In this paper, we trace cross-lingual parameter interference across 30 diagnostic languages, ten evaluated languages, three dense model families, and 989 runs. Our central finding (Figure~\ref{fig:tripartite_concept}) is a \textbf{Tripartite Depth Law} paired with an orthogonal \emph{objective and update-magnitude axis}. We make four contributions:
\begin{itemize}
    \setlength{\itemsep}{1pt}\setlength{\parskip}{0pt}\setlength{\parsep}{0pt}
    \item \textbf{A universal three-zone map and its neural drivers.} Across 30 languages, three model families, and LoRA-to-full fine-tuning, middle layers stay aligned while outer layers diverge, driven by pretrained activation alignment and subword entropy rather than static URIEL distances.
    \item \textbf{Reconciling prior merging studies.} Aligning objectives via Aya instruction supervision lifts weight compatibility 13- to 32-fold---bridging \citet{gain2026mtmerging} and \citet{bandarkar2025layerswap}---while showing language updates can silently outweigh task updates even under matched token budgets.
    \item \textbf{Direct links to linguistic errors.} Across minimal pairs, script retention, and 1.32M UniMorph 4.0 inflections, blending conflicting outer layers induces English code-switching on fragmented scripts---unaffected by norm capping alone---and hurts complex inflections most.
    \item \textbf{Tuning-free safeguards across pairwise and $K$-way merges.} One-line norm capping (\texttt{SCE-Norm}) beats all eight 2023--2025 baselines across 22 pairwise evaluations and $K$-way merges, while soft tripartite protection (\texttt{Diag-SCE-Norm}/\texttt{Rel}) leads multilingual backbones and halts Telugu code-switching.
\end{itemize}

\section{Background and Related Work}
\label{sec:related}

\paragraph{Weight-Space Model Merging.}
Checkpoint averaging showed that interpolating models fine-tuned from a shared initialization improves generalization with no extra inference cost \citep{wortsman2022soups}, and Task Arithmetic formalized skill composition through linear sums of task vectors \citep{ilharco2023editing}. Because naive summation suffers from parameter redundancy and opposing update signs, coordinate-level methods intervene directly on deltas: TIES-Merging trims small updates and resolves sign conflicts by majority election \citep{yadav2023ties}, while DARE randomly drops and rescales delta entries to curb interference \citep{yu2024dare}. Newer coordinate methods weight updates by magnitude: DELLA-Merging replaces uniform dropout with magnitude-ranked stochastic pruning so salient parameters survive rescaling \citep{deep2024della}, and SCE-Merging in FuseChat allocates matrix-level weights by parameter variance while erasing minority-sign entries \citep{wan2024sce}.

Matrix-level methods instead act on layer subspaces. \citet{gargiulo2025tsv} decompose layer updates into Task Singular Vectors (TSV-Merge) and orthogonalize them to reduce subspace overlap, while \citet{marczak2025iso} flatten singular spectra toward isotropy (Iso-C) to improve multi-task component alignment. Beyond analytical rules, \citet{akiba2025evolutionary} use evolutionary search to tune layer-wise merging recipes, though at the cost of iterative validation loops. All of these data-free methods treat merged experts symmetrically and uniformly across depth. We show that cross-lingual transfer violates both assumptions, motivating tuning-free norm capping and depth-aware protection.

\paragraph{Multilingual Depth Specialization and Merging.}
Adapter frameworks like MAD-X first showed that factoring cross-lingual transfer into separate language and task modules improves zero-shot transfer, though by adding architectural bottlenecks \citep{pfeiffer2020madx}. Mechanistic interpretability explains why this modularity emerges inside dense transformers. Using the logit lens, \citet{wendler2024llamas} showed that multilingual LLMs route non-English inputs through an English-like conceptual pivot in middle layers before projecting back to target tokens. \citet{zhao2024multilingualism} characterized this pipeline as input alignment, shared middle processing, and output generation, while \citet{tang2024neurons} localized language-specific neurons predominantly in early and late layers, showing their deactivation impairs target-language fluency. Similarly, \citet{bandarkar2026moe} observed U-shaped routing in Mixture-of-Experts models, with language-specific routing in outer layers and cross-lingual alignment in the middle.

Cross-lingual merging studies report contrasting outcomes across this depth structure. \citet{bandarkar2025iclr} and \citet{bandarkar2025layerswap} showed that combining an English task expert with a target-language expert via outer-layer swapping often beats uniform merging on multilingual math. In contrast, \citet{gain2026mtmerging} documented severe collapse when merging translation experts across distinct target languages, tracing failures to incompatible upper-layer geometry. In pretraining, \citet{aycock2026limits} showed that independently pretrained monolingual models fail to merge when internal representations diverge, establishing representational alignment as a prerequisite for mergeability. We supply the dense weight-space counterpart: mapping how parameter deltas split into three depth zones, reconciling prior disagreements, and testing whether pretrained alignment governs weight conflict.

\paragraph{Tokenization, Typology, and Morphology.}
Cross-lingual transfer often uses typological databases such as WALS \citep{dryer2013wals} and URIEL \citep{littell2017uriel} to pick transfer languages \citep{lin2019choosing}, yet our 30-language audit shows static distances fail to predict weight-space conflict. Multilingual modeling studies further link rich inflectional morphology to higher uncertainty \citep{gerz2018relation,cotterell2018hard} and show that English-centric tokenizers heavily fragment non-Latin scripts and complex words, hurting downstream accuracy \citep{rust2021tokenizer,petrov2023tokenizers}. Multilingual minimal pairs in MultiBLiMP \citep{jumelet2026multiblimp} and inflectional paradigms in UniMorph 4.0 \citep{batsuren2022unimorph} let us trace weight conflict directly to morphosyntactic and morphological errors.

\section{Diagnostic Framework}
\label{sec:diagnostics_framework}

From a pretrained base model $\theta_{\text{base}}$, we train English task experts $\theta_{\text{task}}$ and target-language experts $\theta_{\text{lang}}$ with \emph{Low-Rank Adaptation} (LoRA; \citealp{hu2022lora}) across all linear projections. Before diagnosing or merging, we materialize the exact full-rank delta $\Delta W = \frac{\alpha}{r}BA$ in \texttt{float32} per layer so every metric and merge is mathematically identical to full-checkpoint merging.

\paragraph{Weight-Space Geometry.}
For each layer $l \in \{0,\dots,L-1\}$ and sublayer $m \in \{\text{attn}, \text{mlp}\}$, we compute three diagnostics between the task delta $\Delta\theta_T$ and language delta $\Delta\theta_L$:
\begin{enumerate}
    \setlength{\itemsep}{1pt}\setlength{\parskip}{0pt}
    \item \textbf{Sign-Conflict Rate ($\text{SCR}_{l,m}$):} Extending the coordinate-level sign-interference metric of \citet{yadav2023ties} to individual layers, we measure the fraction of jointly active parameters $S_\tau = \{i : |\Delta\theta_{T,i}| > \tau \land |\Delta\theta_{L,i}| > \tau\}$ ($\tau = 10^{-5}$) with opposing signs:
    \begin{equation}
        \footnotesize
        \text{SCR}_{l,m} = \tfrac{1}{|S_\tau|}\!\sum_{i \in S_\tau}\!\mathbb{I}\!\left[\operatorname{sgn}(\Delta\theta_{T,i}) \neq \operatorname{sgn}(\Delta\theta_{L,i})\right].
    \end{equation}
    \item \textbf{Delta Cosine Similarity ($c_{l,m}$):} Following \citet{ilharco2023editing}, $\cos(\Delta\theta_{T,l,m}, \Delta\theta_{L,l,m})$ measures directional alignment independent of scale.
    \item \textbf{Update Norm Ratio ($\text{NR}_l$):} Motivated by variance weighting in \citet{wan2024sce}, $\|\Delta\theta_{T,l}\|_2 / \|\Delta\theta_{L,l}\|_2$ detects when one expert's updates outweigh the other's.
\end{enumerate}
To test upper-layer drift \citep{gain2026mtmerging}, we also compute \textbf{Upper-Layer Linear CKA} \citep{kornblith2019cka}, comparing top-four-layer hidden states of the base or merged model against the pure language expert on 64 parallel target-language prompts.

\paragraph{Fertility and Paradigm Complexity.}
Because standard word-level fertility \citep{rust2021tokenizer} breaks on space-less scripts (Mandarin, Japanese, Thai), we measure \textbf{Parallel Tokenizer Fertility}: total target subword tokens divided by English tokens over parallel passages \citep{petrov2023tokenizers}. We query URIEL/WALS \citep{littell2017uriel,dryer2013wals} for static morphosyntactic distance, and measure \textbf{Inflectional Subword Expansion} on UniMorph 4.0 \citep{batsuren2022unimorph} as $|T(\text{form})| - |T(\text{lemma})|$, stratified by morphological complexity (feature count plus character Levenshtein distance).

\section{Experimental Setup}
\label{sec:setup}

\paragraph{Models and Controls.}
We evaluate three dense \texttt{-Base} model families spanning 28--40 layers and 49k--151k vocabularies: \texttt{Qwen3-1.7B-Base} and \texttt{Qwen3-8B-Base} \citep{qwen3tech2025}, \texttt{IBM Granite-4.2-8B}, and English-centric \texttt{allenai/Olmo-3-1025-7B} \citep{olmo2025olmo3} as a boundary test (specs in Appendix~\ref{app:protocol}). Following \citet{bandarkar2025iclr}, we use pretrained \texttt{-Base} checkpoints after a 36-run control on post-trained \texttt{Qwen3-1.7B} confirmed catastrophic forgetting, alongside three-seed stability and full-parameter fine-tuning controls (Appendix~\ref{app:controls}).

\paragraph{Languages, Experts, and Benchmarks.}
Downstream evaluation covers ten languages spanning eight scripts, seven families, and analytic to polysynthetic morphology: German (\texttt{de}), Russian (\texttt{ru}), Mandarin (\texttt{zh}), Japanese (\texttt{ja}), Thai (\texttt{th}), Swahili (\texttt{sw}), Bengali (\texttt{bn}), Telugu (\texttt{te}), Turkish (\texttt{tr}), and Quechua (\texttt{qu}). For large-sample predictor analysis on \texttt{Qwen3-1.7B-Base}, we expand our diagnostic pool to \textbf{30 languages} across 15 families and 15 scripts over 488 aligned Belebele FLORES-200 passages. Task experts train on English GSM8K \citep{cobbe2021gsm8k} or COPA \citep{roemmele2011copa}; target-language experts train with matched 400k-token budgets under both unlabeled Wikipedia \emph{continual pretraining} across all 30 languages and human-curated \textbf{Aya} \emph{instruction fine-tuning} across six languages \citep{singh2024aya}.

We evaluate four suites (sizes and protocols in Appendix~\ref{app:protocol}): \textbf{MGSM} \citep{shi2023mgsm} math reasoning across eight languages; \textbf{XCOPA} \citep{ponti2020xcopa} causal commonsense across five languages, including Turkish and Quechua; \textbf{MultiBLiMP} \citep{jumelet2026multiblimp} minimal pairs plus MGSM target-script retention; and lemma-disjoint 5-shot reinflection on \textbf{UniMorph 4.0} \citep{batsuren2022unimorph} across six languages, scored by Exact Match and teacher-forced \emph{Bits-per-Character} (BPC; \citealp{cotterell2018hard}).

\paragraph{Baselines.}
We compare \texttt{base}, \texttt{task\_only}, and \texttt{lang\_only} against eight 2023--2025 merging baselines: Task Arithmetic, TIES, DARE-TIES, DELLA-Merging \citep{deep2024della}, TSV-Merge \citep{gargiulo2025tsv}, Iso-C \citep{marczak2025iso}, SCE-Merging, and Fixed Layer-Swapping (hyperparameters in Appendix~\ref{app:protocol}).

\section{The Tripartite Depth Law}
\label{sec:tripartite_results}

\begin{table}[t]
\centering
\footnotesize
\setlength{\tabcolsep}{4pt}
\begin{tabular}{lcccc}
\toprule
\textbf{Lang} & \textbf{Fert.} & \textbf{Mean SCR} & \textbf{Mean $\cos$} & \textbf{CKA (1.7B/8B)} \\
\midrule
\texttt{zh} & 1.07$\times$ & 0.4993 & +0.0024 & 0.977 / 0.953 \\
\texttt{ja} & 1.32$\times$ & 0.4995 & +0.0018 & 0.949 / 0.961 \\
\texttt{de} & 1.34$\times$ & 0.4995 & +0.0020 & 0.959 / 0.968 \\
\texttt{ru} & 1.49$\times$ & 0.4995 & +0.0017 & 0.989 / 0.962 \\
\texttt{sw} & 1.74$\times$ & 0.4996 & +0.0010 & \textbf{0.569 / 0.700} \\
\texttt{th} & 2.12$\times$ & 0.4994 & +0.0017 & 0.971 / 0.918 \\
\texttt{bn} & 4.22$\times$ & 0.4997 & +0.0010 & 0.971 / 0.938 \\
\texttt{te} & 6.28$\times$ & 0.5000 & +0.0003 & 0.975 / 0.939 \\
\bottomrule
\end{tabular}
\caption{Weight-space diagnostics across eight MGSM languages on \texttt{Qwen3-1.7B-Base} and \texttt{base}-vs.-\texttt{lang\_only} upper-layer Linear CKA at 1.7B and 8B scale. Overall delta cosine drops monotonically with parallel fertility ($\rho=-0.934, p=0.0007$), while low-resource Swahili exhibits severe upper-layer CKA collapse (persisting under \texttt{task\_only} and SCE at $0.570$--$0.585$ / $0.679$--$0.696$).}
\label{tab:diagnostics}
\end{table}

\begin{figure*}[t]
\centering
\includegraphics[width=0.56\textwidth]{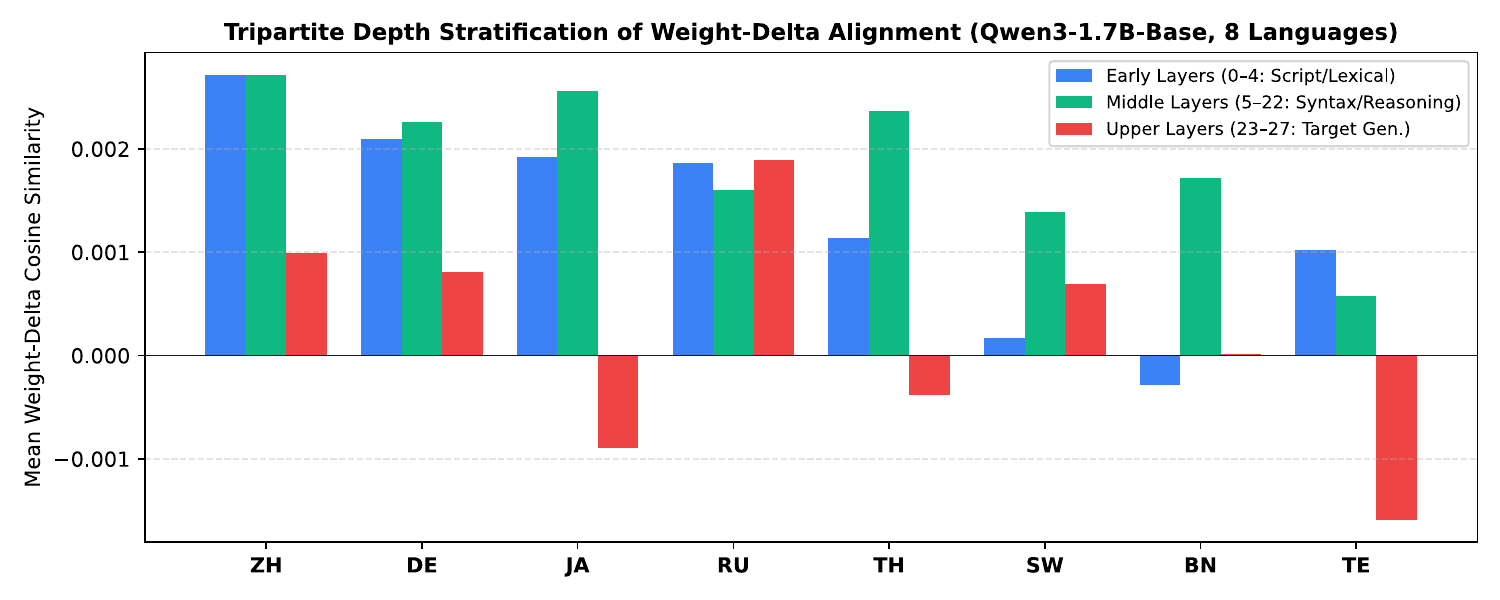}
\caption{Layer-wise weight-delta cosine similarity across eight languages on \texttt{Qwen3-1.7B-Base} (28 layers). Early layers (0--4) track parallel tokenizer fertility ($\rho=-0.857, p=0.0065$); middle layers (5--22) stay positive across all eight languages; upper layers (23--27) diverge negatively on distant Telugu (\texttt{te}) and Thai (\texttt{th}).}
\label{fig:tripartite_empirical}
\end{figure*}

Inspecting weight-delta geometry across transformer depth reveals that cross-lingual interference splits into three distinct regimes (Table~\ref{tab:diagnostics} and Figure~\ref{fig:tripartite_empirical}), mirroring the activation stages reported by \citet{wendler2024llamas} and \citet{zhao2024multilingualism}.

\paragraph{Bottom Sixth: Subword Fragmentation.}
Across the eight MGSM languages on \texttt{Qwen3-1.7B-Base}, overall delta cosine declines almost monotonically as parallel tokenizer fertility rises ($\rho = -0.934, p < 0.001$; Table~\ref{tab:diagnostics}). This drop concentrates in the bottom sixth of the network, where alignment tracks fertility closely ($\rho = -0.857, p = 0.007$) and turns negative on heavily fragmented Bengali. At 8B scale, higher fertility similarly tracks larger accuracy losses under uniform Task Arithmetic, culminating in a 33.2-point drop on Bengali. When a tokenizer breaks a sentence into four to six times more pieces than English, the language expert must rewrite early layers aggressively to reassemble lexical units, pulling weights directly against the English task expert.

\paragraph{Middle Two-Thirds: Shared Reasoning Core.}
Across scales, tasks, and model families, middle-layer mean cosine stays strictly positive in 46 of 47 diagnostic profiles---failing on only one \texttt{Qwen3-8B} Wikipedia pair. Sublayer breakdowns further show higher sign conflict in feed-forward MLP blocks than in self-attention across nearly every regime (Appendix~\ref{app:phase9}). Once early layers map input text into abstract concepts, reasoning shares largely compatible circuits across languages; diluting middle layers with noisy language updates hurts reasoning without improving fluency.

\paragraph{Top Sixth: Morphological Realization and Drift.}
In the top sixth, alignment drops sharply below the middle core in 43 of 47 profiles---including every Granite and OLMo-3 target---turning strictly negative on two-thirds of our 30 languages at 1.7B and on Telugu and Thai at 8B. Meanwhile, low-resource Swahili suffers severe upper-layer Linear CKA collapse, falling to 0.569 at 1.7B and 0.700 at 8B versus above 0.91 on higher-resource languages, corroborating \citet{gain2026mtmerging}.

\begin{table}[t]
\centering
\renewcommand{\arraystretch}{0.90}
\resizebox{\columnwidth}{!}{%
\begin{tabular}{lcccc}
\toprule
\textbf{Predictor ($n=30$, \texttt{1.7B-Base})} & \textbf{Ov.\ $\cos$} & \textbf{Ov.\ SCR} & \textbf{Z1 $\cos$} & \textbf{Ctrl Fert.\ $p$} \\
\midrule
Static URIEL (\texttt{syntax\_knn}) & $-$0.089 & +0.064 & +0.238 & $p>0.28$ (n.s.) \\
Parallel Fertility (Belebele)       & $-$0.353 & \textbf{+0.363}$^{*}$ & $-$0.166 & --- \\
Base Pretrained \texttt{CKA}$_{\text{Z3}}$ & \textbf{+0.462}$^{*}$ & \textbf{$-$0.369}$^{*}$ & +0.206 & $p=0.050$ (Z2) \\
Base Pretrained $\cos_{\text{Z3}}$  & \textbf{+0.441}$^{*}$ & \textbf{$-$0.381}$^{*}$ & \textbf{+0.480}$^{**}$ & \textbf{$p=0.012$} (Z1) \\
Subword Entropy (bits)              & \textbf{+0.446}$^{*}$ & \textbf{$-$0.463}$^{**}$ & +0.265 & \textbf{$p=0.023$} (SCR) \\
\bottomrule
\end{tabular}}
\caption{Spearman $\rho$ predicting fine-tuned weight conflict across $n=30$ languages ($^*p<0.05$, $^{**}p<0.01$; full details in Appendix~\ref{app:phase12}). Pretrained activation alignment to English and subword entropy govern conflict even controlling for fertility, whereas static URIEL fails.}
\label{tab:mech_30lang}
\end{table}

\paragraph{Scaling to 30 Languages and Neural Drivers.}
Expanding to 30 languages across 15 families and 15 scripts on \texttt{Qwen3-1.7B-Base} confirms the Tripartite Depth Law at scale (Table~\ref{tab:diag_30lang}). Middle-layer cosine stays strictly positive in all 30 languages, exceeding upper layers in 29 of 30 (Wilcoxon $p<10^{-8}$) and early layers in 24 of 30 ($p<10^{-4}$), identically across Latin and non-Latin scripts. Crucially, while parallel fertility still tracks sign conflict, \emph{static URIEL distances attenuate to non-significance} (Table~\ref{tab:mech_30lang}). Instead, two model-intrinsic properties measured on the untouched pretrained backbone \emph{before} fine-tuning---upper-layer activation alignment to English and subword Shannon entropy---govern weight conflict even after controlling for fertility. Echoing \citet{aycock2026limits}, conflict reflects how a specific backbone already represents a language, explaining why live diagnostics beat static typological tables.

\paragraph{Controls Across Seeds, Capacity, and Families.}
Four controls rule out noise, adapter rank, task specificity, and model-family artifacts (Appendices~\ref{app:controls},~\ref{app:phase9}). Across three Bengali seeds, between-language sign-conflict variance is $2.48\times$ seed variance. Scaling from LoRA rank 64 through 256 to full \texttt{bf16} fine-tuning preserves both the middle peak and the exact fertility order across German, Bengali, and Telugu. Finally, positive middle layers and upper-layer drops replicate on COPA across five languages and across both \texttt{Granite-4.2-8B} and \texttt{OLMo-3-1025-7B}, though OLMo-3's post-norm design keeps early layers elevated.

\subsection{The Orthogonal Objective and Norm Axis}
\label{sec:aya_axis}

Comparing Wikipedia continual-pretraining experts against human-curated \textbf{Aya} instruction experts across six languages uncovers an orthogonal axis reconciling prior literature (Appendix~\ref{app:aya_detail}, Table~\ref{tab:aya_full}, Figure~\ref{fig:aya_vs_wiki}).

First, \emph{aligning objectives lifts baseline compatibility dramatically}. Switching from raw Wikipedia text to Aya QA supervision raises mean delta cosine 13- to 32-fold across all six languages, lifting Task Arithmetic by 3.7 points on average---including +25.6 on Bengali and +11.2 on Telugu. This reconciles strong instruction-aligned merging \citep{bandarkar2025layerswap} with mismatched-task collapse \citep{gain2026mtmerging}. Yet early-layer cosine still dips negative strictly on fragmented non-Latin scripts such as Bengali and Telugu, while Swahili stays positive.

Second, Aya supervision \emph{falsifies that matched token budgets prevent magnitude dominance}. Under identical 400k-token budgets, learning rates, and rank, Aya experts develop roughly twice the L2 norm of Wikipedia experts on Mandarin, Swahili, Russian, and Japanese. On Mandarin, where the task-to-language norm ratio drops to 0.895, squared-variance weighting in SCE hands 56\% of the merge weight to the weaker language adapter, dropping SCE 18 points below Layer Swapping at 60.8\% versus 78.8\%.

\section{Linguistic Consequences of Interference}
\label{sec:linguistic_probing}

To verify what aspects of human language break when weight updates interfere, we probe \texttt{Qwen3-8B-Base} across target-script fidelity, formal morphosyntax, and inflectional paradigms (Table~\ref{tab:ling_summary}; full per-language breakdowns in Appendix~\ref{app:h4_detail}, Tables~\ref{tab:h4_full}--\ref{tab:unimorph_full}).

\begin{table*}[t]
\centering
\renewcommand{\arraystretch}{0.89}
\resizebox{\textwidth}{!}{%
\begin{tabular}{lccccccc}
\toprule
\textbf{Method (\texttt{Qwen3-8B-Base})} & \textbf{BLiMP \texttt{tr}} & \textbf{\texttt{bn} Scr / CS\%$\downarrow$} & \textbf{\texttt{te} Scr / CS\%$\downarrow$} & \textbf{UniMorph EM} & \textbf{Hi-EM} & \textbf{Avg.\ BPC$\downarrow$} & \textbf{Hi-BPC$\downarrow$} \\
\midrule
Task Expert Only (\texttt{en})     & 72.8 & 98.7 / 0.0 & 97.0 / 0.0 & 44.54 & 29.56 & 0.6325 & 0.8532 \\
Task Arithmetic                    & 74.2 & 93.0 / 1.2 & 89.3 / 2.5 & 44.59 & 29.89 & \textbf{0.6123} & \textbf{0.8187} \\
TIES-Merging                       & 73.4 & 90.5 / 1.2 & 90.8 / 3.8 & 43.97 & 29.42 & 0.6139 & 0.8229 \\
SCE-Merging                        & 73.2 & 92.8 / 6.2 & 93.2 / 3.8 & 44.10 & 30.11 & 0.6230 & 0.8393 \\
Fixed Layer-Swapping               & \textbf{74.8} & \textbf{99.0} / \textbf{0.0} & \textbf{98.7} / \textbf{0.0} & \textbf{44.94} & \textbf{30.25} & 0.6169 & 0.8250 \\
\midrule
\textbf{\texttt{SCE-Norm} (norm cap only)} & 73.2 & 92.8 / 6.2 & 93.2 / 3.8 & 44.03 & 30.11 & 0.6231 & 0.8394 \\
\textbf{\texttt{Diag-SCE-Norm} (Ours)} & 73.8 & 95.7 / 1.2 & 97.6 / \textbf{0.0} & 44.12 & 29.83 & 0.6222 & 0.8377 \\
\textbf{\texttt{Diag-SCE-Rel} (0-Thr)} & 73.4 & 93.2 / 3.8 & 97.2 / \textbf{0.0} & 44.12 & \textbf{30.25} & 0.6225 & 0.8384 \\
\bottomrule
\end{tabular}}
\caption{Linguistic probing on \texttt{Qwen3-8B-Base}: MultiBLiMP Turkish ($n=500$), MGSM script retention / English code-switching (\textbf{CS\%}, $n=80$/lang) on \texttt{bn}/\texttt{te}, and 6-language UniMorph 4.0 reinflection (full tables in Appendix~\ref{app:h4_detail}). \texttt{SCE-Norm} leaves CS identical to raw SCE, while soft outer-layer protection (\texttt{Diag-SCE-Norm}/\texttt{Rel}) halts \texttt{te} CS ($0.0\%$), cuts \texttt{bn} CS $5\times$, and ties for top Hi-EM ($30.25\%$).}
\label{tab:ling_summary}
\end{table*}

\paragraph{Script Retention, Code-Switching, and Morphosyntax.}
Analyzing 80 MGSM generations across all six non-Latin scripts reveals a sharp fertility split (Table~\ref{tab:ling_summary}). On well-tokenized Mandarin, Japanese, Russian, and Thai, merging preserves 96--99\% target-script characters with virtually no English code-switching. On fragmented Bengali and Telugu, however, uniform merging induces up to 6.2\% full English code-switching even though unmerged \texttt{task\_only} keeps 97--99\% target script and zero code-switching. Crucially, Table~\ref{tab:ling_summary} reveals a \textbf{double dissociation}: norm capping alone in \texttt{SCE-Norm} leaves code-switching identical to raw SCE, whereas soft outer-layer protection in \texttt{Diag-SCE-Norm} eliminates Telugu code-switching, cuts Bengali code-switching fivefold, and lifts Turkish MultiBLiMP accuracy. Hard Layer Swapping leads morphosyntax on Qwen3 but fails across architectures below.

\paragraph{Inflectional Paradigms and Complexity Cliffs.}
Probing six UniMorph 4.0 languages totaling 1.32M cells shows how subword fragmentation tracks morphological synthesis (Figure~\ref{fig:phase8}b). On fusional German and Russian, inflections add under half a subword beyond the lemma, whereas Turkish, Bengali, Quechua, and Telugu add two to five and a half subwords per inflected form, explaining their early-layer conflicts. Under \texttt{task\_only}, exact match drops nearly 30 points from low- to high-complexity inflections while BPC more than doubles, peaking at 1.912 on Quechua. Merging lowers high-complexity BPC across methods; within the SCE family, \texttt{Diag-SCE-Norm} and \texttt{Diag-SCE-Rel} improve exact match and BPC over raw SCE and \texttt{SCE-Norm}, and zero-threshold \texttt{Diag-SCE-Rel} ties Layer Swapping for best high-complexity exact match at 30.25\%.

\section{Mitigation: Norm-Stabilized Diagnostic Merging}
\label{sec:mitigation}

Our diagnostics imply two design rules: prevent language deltas from hijacking middle reasoning layers in norm, and shield outer target-language layers softly without brittle hard cutoffs. We propose two tuning-free fixes, alongside earlier unnormalized \texttt{Typo-SCE v3} and \texttt{Diag-SCE} ablations (Appendix~\ref{app:protocol}).

\paragraph{Axis 1 Fix: Per-Matrix Norm Capping (\texttt{SCE-Norm}).}
To prevent magnitude dominance with \emph{zero} hyperparameters, \textbf{\texttt{SCE-Norm}} caps each target-language delta matrix to at most the task delta's Euclidean norm prior to standard SCE:
\begin{equation}
\small
\tilde{\Delta}\theta_L^{(l)} = \bar{\Delta}\theta_L^{(l)} \cdot \min\!\left(1,\; \frac{\|\Delta\theta_T^{(l)}\|_2}{\|\bar{\Delta}\theta_L^{(l)}\|_2 + \varepsilon}\right).
\label{eq:scenorm}
\end{equation}
For simultaneous $K$-way merges, we first average the $K$ language deltas into a barycenter $\bar{\Delta}\theta_L = \frac{1}{K}\sum_{k=1}^{K}\Delta\theta_{L_k}$ before applying Eq.~\eqref{eq:scenorm}.

\paragraph{Axis 2 Fix: Soft Tripartite Protection (\texttt{Diag-SCE-Norm} / \texttt{Rel}).}
Because norm capping alone leaves outer-layer script interference untouched (Table~\ref{tab:ling_summary}), \textbf{\texttt{Diag-SCE-Norm}} combines Eq.~\eqref{eq:scenorm} with TIES sign resolution and soft depth weighting split at $L_{\text{e}}=\mathrm{round}(L/6)$ and $L_{\text{u}}=L-L_{\text{e}}$. Since high-dimensional cosines concentrate near $10^{-3}$, it maps each layer's cosine $c_l$ to conflict intensity $\tilde{\kappa}_l = \operatorname{clip}((0.006 - c_l)/0.008, 0, 1)$, ramping outer-zone language weight as $w_L = 0.35 + 0.30\tilde{\kappa}_l$ while favoring the task expert in the middle core at $w_T = 0.78 + 0.08\tilde{\kappa}_l$ (pruning densities in Appendix~\ref{app:protocol}). Removing cosine constants entirely, \textbf{\texttt{Diag-SCE-Rel}} anchors conflict to each pair's middle-layer mean alignment $\bar{c}_{\text{mid}}$:
\begin{equation}
\small
\tilde{\kappa}_l^{\text{rel}} = \operatorname{clip}\!\left(1 - \frac{c_l}{\max(\bar{c}_{\text{mid}},\, 10^{-6})},\; 0,\; 1\right).
\label{eq:diagrel}
\end{equation}

\begin{table*}[t]
\centering
\renewcommand{\arraystretch}{0.83}
\resizebox{\textwidth}{!}{%
\begin{tabular}{lccccccc}
\toprule
\textbf{Method (All 22 7B--8B Evals, $n=5{,}500$)} & \textbf{\texttt{Qwen3} W(8)} & \textbf{\texttt{Granite} (4)} & \textbf{\texttt{Qwen3} Aya(6)} & \textbf{\texttt{OLMo-3} (4)} & \textbf{18-Avg.} & \textbf{22-Avg.} & \textbf{Wilcoxon $p$ (\texttt{SCE-Norm}, 22)} \\
\midrule
Task Expert Only (\texttt{en})      & 66.50 & 42.90 & 62.73 & 14.40 & 60.00 & 51.71 & --- \\
\midrule
Iso-C \citep{marczak2025iso}        & 16.60 & 34.70 & 43.80 & 7.50 & 29.69 & 25.65 & $p<10^{-5}$ (21/0/1) \\
TSV-Merge \citep{gargiulo2025tsv}   & 55.45 & 39.00 & 45.40 & 13.80 & 48.44 & 42.15 & $p=0.00005$ (21/0/1) \\
TIES-Merging \citep{yadav2023ties}  & 56.95 & 41.00 & 54.73 & 12.80 & 52.67 & 45.42 & $p=0.00002$ (22/0/0) \\
Task Arithmetic \citep{ilharco2023editing} & 58.00 & 37.10 & 56.73 & 13.20 & 52.93 & 45.71 & $p=0.00027$ (17/0/5) \\
DELLA-Merging \citep{deep2024della} & 63.60 & 34.60 & 51.33 & 13.80 & 53.07 & 45.93 & $p=0.00110$ (15/2/5) \\
DARE-TIES \citep{yu2024dare}        & 58.00 & 39.00 & 57.67 & 12.60 & 53.67 & 46.20 & $p=0.00021$ (18/1/3) \\
Fixed Layer-Swapping \citep{bandarkar2025iclr} & 65.10 & 35.40 {\scriptsize(crash)} & 61.53 & 11.80 & 57.31 & 49.04 & $p=0.00862$ (15/1/6) \\
SCE-Merging \citep{wan2024sce}      & 65.20 & 43.10 & 57.47 {\scriptsize(hijack)} & \textbf{15.00} & 57.71 & 49.95 & $p=0.00488$ (14/5/3) \\
\midrule
\textbf{\texttt{SCE-Norm} (Ours, \#1 / 22)} & 66.05 & 44.10 & 60.93 & \textbf{15.00} & 59.47 & \textbf{51.38} & \textbf{\#1 vs.\ all 8 baselines} \\
\textit{Static Tripartite ($\tilde{\kappa}\equiv 0$)} & 65.45 & 43.90 & \textbf{61.80} & 14.10 & 59.44 & 51.20 & $+4.8$ on \texttt{zh} Aya \\
\textbf{Typo-SCE v3 / Diag-SCE (Ours)} & \textbf{66.35}/66.00 & 43.30/\textbf{44.90} & 58.00/58.20 & 14.20/14.90 & 58.44/58.71 & 50.40/50.75 & --- \\
\textbf{Diag-SCE-Rel (Zero-Thresh)} & 65.15 & 44.40 & 61.73 & 13.90 & 59.40 & 51.13 & Beats all 8 baselines (18) \\
\textbf{Diag-SCE-Norm (Ours, \#1 / 18)} & 65.45 & 44.60 & 61.73 & 13.80 & \textbf{59.58} & 51.25 & $p\le 0.026$ vs.\ 8 base (18) \\
\bottomrule
\end{tabular}}
\caption{Grand cross-regime synthesis across all 22 7B--8B MGSM evals ($n=5{,}500$; 3 families, 2 objectives) vs.\ eight 2023--2025 baselines (TSV-Merge $\alpha=1/K$; $\alpha=1$ scores $36.62\%$). \textbf{\texttt{SCE-Norm}} ranks \#1 overall ($51.38\%$, exact Wilcoxon $p<0.009$ vs.\ all 8); \textbf{\texttt{Diag-SCE-Norm}} leads the 18 multilingual evals ($59.58\%$, $p\le 0.026$).}
\label{tab:grand_18}
\end{table*}

\begin{figure*}[t]
\centering
\includegraphics[width=0.76\textwidth]{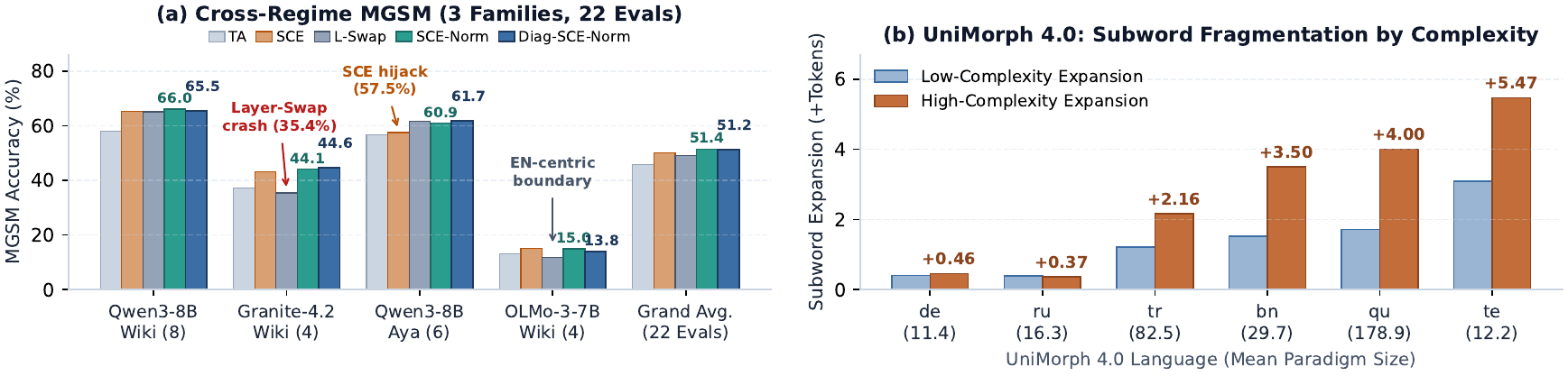}
\caption{\textbf{(a)} Cross-regime MGSM across 22 7B--8B evals ($n=5{,}500$): \texttt{SCE-Norm} and \texttt{Diag-SCE-Norm} avoid Layer-Swap's Granite crash and SCE's Aya hijack (\texttt{OLMo-3-7B} marks the English-centric boundary); \textbf{(b)} UniMorph 4.0 inflectional subword expansion.}
\label{fig:phase8}
\end{figure*}

\paragraph{Cross-Regime Pairwise Evaluation.}
Table~\ref{tab:grand_18} and Figure~\ref{fig:phase8}a synthesize all 22 7B--8B MGSM evaluations across three model families and two objectives (per-language tables in Appendix~\ref{app:breakdowns}). Symmetric 2024--2025 baselines struggle sharply under task--language asymmetry: \texttt{Iso-C} collapses by flattening sharp top-$k$ reasoning singular values into tail noise, \texttt{TSV-Merge} amplifies noisy language subspaces in the middle core, and \texttt{DELLA} degrades heavily on Granite and Aya. Layer Swapping crashes on Granite and at 1.7B, while raw SCE suffers Mandarin Aya norm hijacking. Across all 22 evaluations, zero-hyperparameter \textbf{\texttt{SCE-Norm}} ranks first overall at 51.38\%, beating all eight baselines significantly (exact Wilcoxon $p<0.009$). Across the 18 multilingual-capable evaluations, \textbf{\texttt{Diag-SCE-Norm}} ranks first at 59.58\%, beating all eight baselines ($p\le 0.026$) and rescuing Mandarin Aya by 19.6 points. English-centric \texttt{OLMo-3-7B}, where task deltas already dominate in norm, marks the boundary where plain norm capping suffices.

\begin{table}[t]
\centering
\renewcommand{\arraystretch}{0.83}
\resizebox{\columnwidth}{!}{%
\begin{tabular}{lcccc}
\toprule
\textbf{Method (\texttt{Qwen3-8B}, $K$-Way)} & \textbf{$K{=}4$ Wiki} & \textbf{$K{=}6$ Aya} & \textbf{Macro} & \textbf{Micro} \\
\midrule
Task Expert Only (\texttt{en})  & 55.50 & 62.73 & 59.12 & 59.84 \\
\midrule
Iso-C \citep{marczak2025iso}    & 7.80  & 15.27 & 11.54 & 12.28 \\
DELLA-Merging \citep{deep2024della} & 25.50 & 37.27 & 31.39 & 32.56 \\
TSV-Merge \citep{gargiulo2025tsv} & 21.60 & 45.27 & 33.44 & 35.80 \\
Task Arithmetic                 & 20.80 & 47.80 & 34.30 & 37.00 \\
TIES-Merging                    & 31.10 & 41.00 & 36.05 & 37.04 \\
SCE-Merging                     & 50.50 & 38.73 & 44.61 & 43.44 \\
Fixed Layer-Swapping            & 52.80 & \textbf{61.20} & 57.00 & 57.84 \\
\midrule
\textbf{\texttt{Diag-SCE-Rel} (Ours)} & 53.60 & 59.53 & 56.56 & 57.16 \\
\textbf{\texttt{Diag-SCE-Norm} (Ours)} & 54.20 & 59.80 & 57.00 & 57.56 \\
\textbf{\texttt{SCE-Norm} (Ours, \#1)} & \textbf{55.70} & 61.07 & \textbf{58.39} & \textbf{58.92} \\
\bottomrule
\end{tabular}}
\caption{Simultaneous $K$-way MGSM accuracy (\%, $n=250$/lang) for one unified \texttt{Qwen3-8B-Base} checkpoint ($K=4$ Wiki, $K=6$ Aya; per-language breakdown in Appendix~\ref{app:phase12}).}
\label{tab:kway_summary}
\end{table}

\paragraph{Simultaneous $K$-Way Merging and XCOPA.}
Merging a single unified checkpoint across $K$ languages amplifies norm dominance dramatically, driving the aggregate task-to-language norm ratio down to 0.96 on $K=4$ Wiki and 0.46 on $K=6$ Aya (Table~\ref{tab:kway_summary}; Appendix~\ref{app:phase12}). Symmetric baselines collapse on $K=4$ Wiki, and raw \texttt{SCE} drops 24.0 points on $K=6$ Aya. Applying \textbf{\texttt{SCE-Norm}} to the language barycenter ranks first overall at 58.39\% macro and 58.92\% micro accuracy---beating \texttt{task\_only} on $K=4$ Wiki and surging 22.34 points over raw \texttt{SCE} on $K=6$ Aya, including +4.4 on Telugu. On five-language XCOPA (Appendix~\ref{app:xcopa_ablation}), \texttt{Diag-SCE-Rel} at 63.64\% and \texttt{Diag-SCE-Norm} at 63.48\% outperform \texttt{SCE-Norm} and all uniform baselines, while zone ablations confirm all three depth zones add value.

\paragraph{Disentanglement, Sensitivity, and Capacity.}
Three controls verify robustness (Appendix~\ref{app:phase9}, Figure~\ref{fig:phase9}). Component disentanglement confirms norm capping drives the main 1.44-point gain over raw SCE ($p=0.0049$), whereas soft tripartite zones are strictly required to halt code-switching, lift XCOPA and UniMorph, and close the remaining Mandarin Aya gap. Sweeping the cosine ceiling $25\times$ and varying outer weights yields a flat 62.5\%--64.6\% plateau far above raw SCE. Finally, scaling LoRA rank from 64 to 256 and to full fine-tuning steadily erodes Task Arithmetic, while \texttt{Diag-SCE-Norm} and \texttt{Diag-SCE-Rel} climb at higher rank and remain most stable under full fine-tuning.

\section{Discussion and Conclusion}
\label{sec:discussion}

\paragraph{Practitioner Rule.}
When a backbone's multilingual coverage is weak or unknown---as on English-centric \texttt{OLMo-3-7B}---or when merging across $K>2$ languages simultaneously, one-line \texttt{SCE-Norm} provides a strong zero-hyperparameter default that stops norm hijacking without over-weighting weak outer layers. On multilingual-capable backbones where script fidelity, Aya supervision, or cross-task transfer matters, soft tripartite protection (\texttt{Diag-SCE-Norm} or zero-threshold \texttt{Diag-SCE-Rel}) preserves reasoning while halting code-switching. Our 30-language audit explains why live diagnostics beat static heuristics: merge conflict follows pretrained activation alignment and subword entropy rather than external typological tables.

\paragraph{Conclusion.}
Across 989 runs spanning three 7B--8B families, two objectives, 30 diagnostic languages, pairwise and $K$-way merges, and four benchmarks, we established a universal Tripartite Depth Law and an orthogonal norm-dominance axis. Per-matrix norm capping (\texttt{SCE-Norm}) beats all eight 2023--2025 baselines across pairwise and multi-language merges, while soft tripartite protection (\texttt{Diag-SCE-Norm}/\texttt{Rel}) leads multilingual backbones and eliminates Telugu code-switching.

\section*{Limitations}
Several limitations warrant note. First, while our 30-language diagnostics confirm the Tripartite Depth Law and link weight conflict to pretrained activation alignment and subword entropy, \texttt{Qwen3-8B-Base} exhibits Layer-1 outlier spikes and \texttt{OLMo-3-7B}'s post-norm architecture keeps early layers elevated (Appendix~\ref{app:phase9}). Second, while our rank-scaling ladder confirms full-parameter generalization at 1.7B scale, testing 8B+ full fine-tuning merges and sparse MoE merges remains future work. Third, while we validate simultaneous $K=4$ and $K=6$ multi-language merging, scaling beyond ten simultaneous languages and to open-ended generation remains open.

\section*{Ethics Statement}
All experiments rely exclusively on publicly available open-weight models and standard academic benchmarks. Compute-free, linguistically principled model merging lowers hardware and data barriers for extending reasoning capabilities to underrepresented and morphologically complex languages without requiring costly joint multilingual retraining.

\bibliography{references}

\appendix
\raggedbottom

\section{Implementation, Training Protocol, and Reproducibility}
\label{app:protocol}
Every experimental run reported in this paper (989 runs total) is logged with a unique run identifier, full hyperparameter specification, benchmark metrics, and hardware metadata in our machine-readable ledger (\texttt{journal/EXPERIMENTS.jsonl}). Our four evaluated backbones span three dense model families: \texttt{Qwen3-1.7B-Base} (28 layers, 151k vocab), \texttt{Qwen3-8B-Base} (36 layers, 151k vocab), \texttt{IBM Granite-4.2-8B} (40 layers, 49k vocab), and \texttt{allenai/Olmo-3-1025-7B} (32 layers, 100k vocab). Evaluation sample sizes are $n=250$ per language on MGSM, $n=500$ per language on XCOPA and MultiBLiMP, $n=80$ generations per non-Latin language for script retention, and $n=240$ held-out forms per language on UniMorph 4.0. All task and language experts use LoRA \citep{hu2022lora} with rank $r=64$, scaling $\alpha=128$, and dropout $0.05$, applied to all seven linear projections per transformer block (\texttt{q\_proj, k\_proj, v\_proj, o\_proj, gate\_proj, up\_proj, down\_proj}). Experts are trained in \texttt{bf16} using AdamW with learning rate $10^{-4}$, a cosine decay schedule, sequence length $512$, effective batch size $16$, and a strictly matched budget of 400k tokens per expert on a single NVIDIA RTX PRO 6000 Blackwell GPU.

To merge 8B checkpoints without exceeding workstation CPU memory, our merging pipeline retains only compact LoRA factors plus a single \texttt{bf16} base-weight backup in host memory, materializing each dense \texttt{float32} delta $\Delta W = \frac{\alpha}{r}BA$ on GPU one parameter matrix at a time. Baseline hyperparameters follow standard recommendations: Task Arithmetic uses equal scaling ($\alpha=1/K$); TIES-Merging and DARE-TIES use pruning density $p=0.5$; DELLA-Merging \citep{deep2024della} uses MAGPRUNE drop probability $p=0.5, \epsilon=0.2$; TSV-Merge \citep{gargiulo2025tsv} and Iso-C \citep{marczak2025iso} compute exact thin SVDs via QR reduction on LoRA factors ($B=Q_B R_B, A^\top=Q_A R_A$) with polar orthogonalization (testing both $\alpha=1/K$ and $\alpha=1.0$ for TSV-Merge); SCE-Merging uses density $p=0.6$; and Fixed Layer-Swapping assigns the bottom and top $L/6$ blocks exclusively to \texttt{lang\_only} and the middle $2L/3$ blocks exclusively to \texttt{task\_only}. For \texttt{Diag-SCE-Norm} and \texttt{Diag-SCE-Rel}, TIES pruning density is $p_l = 0.72 - 0.10\tilde{\kappa}_l$ in the outer zones ($l<L_{\text{e}}$ or $l\ge L_{\text{u}}$) and $p_l = 0.80 - 0.08\tilde{\kappa}_l$ in the middle core. For earlier unnormalized ablations in Table~\ref{tab:grand_18}, \texttt{Typo-SCE v3} scales matrix variances $(v_T, v_L)$ and TIES density $p_l$ via normalized linguistic distances $(d_{\text{fert}}, d_{\text{syn}}, d_{\text{morph}})$ as $(v_T, v_L(1+0.35 d_{\text{fert}}), .65)$ for $l<L_{\text{e}}$, $(v_T(1+0.30 d_{\text{syn}}), v_L, .78)$ for $L_{\text{e}}\le l<L_{\text{u}}$, and $(v_T, v_L(1+0.40 d_{\text{morph}}), .62)$ for $l\ge L_{\text{u}}$; database-free \texttt{Diag-SCE} replaces $(d_{\text{fert}}, d_{\text{syn}}, d_{\text{morph}})$ with measured conflict $\kappa_l = \operatorname{clip}((0.0025-c_l)/0.004, 0, 1)$. MGSM uses greedy decoding (\texttt{max\_new\_tokens=384}, with \texttt{enable\_thinking=False} on non-base Qwen3 models); XCOPA evaluates length-normalized log-likelihood over the two candidate continuations; and UniMorph 4.0 uses strictly lemma-disjoint 5-shot prompts ($n=120$ Low-Complexity and $n=120$ High-Complexity cells per language) to prevent stem memorization.

\section{Validation Controls and Small-Scale Behavior}
\label{app:controls}

Before drawing architectural conclusions at 8B scale, we ran three targeted controls on 1.7B models to verify backbone regime choice, signal-to-noise ratio, and LoRA fidelity.

\paragraph{Post-Trained Forgetting Control.}
On instruction-tuned \texttt{Qwen3-1.7B} across four languages (\texttt{de, sw, bn, ja}; 36 runs), further fine-tuning triggered catastrophic forgetting: the untouched \texttt{base} checkpoint achieved $38.5\%$ MGSM accuracy, outperforming both \texttt{task\_only} ($30.7\%$) and \texttt{lang\_only} ($31.1\%$). This control validated following \citet{bandarkar2025iclr} by conducting our primary transfer study on pretrained \texttt{-Base} checkpoints, where task adaptation produces large positive gains over base accuracy.

\paragraph{Random-Seed Noise Control (\texttt{A1}).}
To test whether layer-wise sign-conflict rates reflect linguistic structure rather than stochastic optimization noise, we trained three independent Bengali language experts on \texttt{Qwen3-1.7B-Base} using random seeds 42, 1337, and 2026. Within-language seed-to-seed SCR standard deviation was $0.000106$, compared to $0.000263$ across the eight MGSM languages---a $2.48\times$ signal-to-noise ratio. Furthermore, same-language seed deltas aligned strongly ($\cos = +0.0240$), an order of magnitude above cross-lingual alignment ($-0.0002$ to $+0.0028$).

\paragraph{Full-Parameter SFT Control (\texttt{A4}).}
To verify whether merged high-rank LoRA ($r=64$) deltas approximate full-parameter fine-tuning geometry, we trained full-parameter \texttt{bf16} experts on \texttt{Qwen3-1.7B-Base} for German and Bengali (28 layers). Layer-wise comparisons confirmed statistically significant rank correlation between LoRA and full SFT (\texttt{de} SCR $\rho=0.432, p=0.022$; \texttt{bn} cosine $\rho=0.420, p=0.026$), an identical tripartite depth curve (middle peak $+0.0041$ dropping to $+0.00028$ in upper layers on \texttt{de}), and the exact cross-language ordering (\texttt{de} cosine $+0.00229 >$ \texttt{bn} $+0.00201$). Because layer-wise correlation fell below our pre-registered 0.80 threshold (full SFT additionally modifies input embeddings and layer norms at full rank), we report this control candidly as partial support.

\paragraph{1.7B Scaling Baseline.}
Table~\ref{tab:qwen17b} reports complete eight-language MGSM accuracy on \texttt{Qwen3-1.7B-Base}. Notably, fixed Layer Swapping---which is competitive at 8B scale---collapses by more than five points at 1.7B scale ($34.25\%$ vs.\ \texttt{task\_only} $39.95\%$), whereas variance-normalized SCE, \texttt{Typo-SCE v3}, and \texttt{Diag-SCE} all match or exceed \texttt{task\_only}. This scale sensitivity indicates that smaller models lack sufficient representational redundancy to tolerate hard layer cutoffs.

\begin{table*}[t]
\centering
\footnotesize
\setlength{\tabcolsep}{4.5pt}
\begin{tabular}{lccccccccc}
\toprule
\textbf{Method (\texttt{Qwen3-1.7B-Base})} & \texttt{de} & \texttt{ru} & \texttt{zh} & \texttt{ja} & \texttt{th} & \texttt{sw} & \texttt{bn} & \texttt{te} & \textbf{Avg.} \\
\midrule
Base              & 16.8 & 19.6 & 36.8 & 34.4 & 33.2 & 4.8  & 18.0 & 10.0 & 21.70 \\
Task Only         & 51.2 & 58.0 & 60.8 & \textbf{46.8} & 46.8 & 6.4  & 33.2 & 16.4 & 39.95 \\
\midrule
Task Arith.       & 50.4 & 45.6 & 57.2 & 32.8 & 33.6 & 4.4  & 30.0 & 13.2 & 33.40 \\
TIES              & 49.2 & 47.2 & 58.8 & 32.8 & 40.4 & 4.0  & 27.2 & 13.2 & 34.10 \\
Layer-Swap        & 50.8 & 50.8 & 57.6 & 31.6 & 38.0 & 6.4  & 24.4 & 14.4 & 34.25 \\
DARE-TIES         & 48.4 & 51.2 & 59.2 & 34.8 & 36.0 & 5.2  & 30.4 & 14.8 & 35.00 \\
SCE               & 55.2 & 58.8 & 61.6 & 42.4 & \textbf{48.4} & 6.4  & 35.6 & 15.6 & \textbf{40.50} \\
\textbf{Typo-SCE v3} & \textbf{55.6} & \textbf{60.0} & 60.8 & 40.4 & 47.2 & 6.4  & 36.0 & \textbf{16.8} & 40.40 \\
\textbf{Diag-SCE} & 54.8 & 59.6 & \textbf{62.8} & 41.6 & 45.2 & \textbf{6.8}  & \textbf{36.8} & 15.2 & 40.35 \\
\bottomrule
\end{tabular}
\caption{Complete 8-language MGSM scaling baseline (\%, $n=250$/lang) on \texttt{Qwen3-1.7B-Base}. Unscaled merging including fixed Layer-Swapping collapses by 5--7 points at 1.7B scale, whereas SCE, \texttt{Typo-SCE v3}, and \texttt{Diag-SCE} preserve or exceed \texttt{task\_only}.}
\label{tab:qwen17b}
\end{table*}

\section{Per-Language MGSM Breakdowns Across Models and Objectives}
\label{app:breakdowns}

This appendix provides the full per-language results underlying the cross-regime summary in Table~\ref{tab:grand_18} across our four 7B--8B experimental settings (three independent dense model families and two language-expert objectives).

\begin{table*}[t]
\centering
\footnotesize
\setlength{\tabcolsep}{4.5pt}
\begin{tabular}{lccccccccc}
\toprule
\textbf{Method (\texttt{Qwen3-8B-Base} Wiki)} & \texttt{de} & \texttt{ru} & \texttt{zh} & \texttt{ja} & \texttt{th} & \texttt{sw} & \texttt{bn} & \texttt{te} & \textbf{8-Lang Avg.} \\
\midrule
Base (\texttt{Qwen3-8B-Base}) & 2.0  & 14.0 & 6.0  & 16.4 & 13.6 & 1.6  & 12.8 & 18.0 & 10.55 \\
Task Expert Only (\texttt{en}) & 79.2 & 82.4 & 80.8 & 70.4 & 76.4 & 34.4 & 64.0 & 44.4 & 66.50 \\
\midrule
Task Arithmetic               & 75.2 & 70.0 & \textbf{82.4} & 64.4 & 70.4 & 34.0 & 30.8 & 36.8 & 58.00 \\
TIES-Merging                  & 69.6 & 65.6 & 78.8 & 63.2 & 72.4 & 31.2 & 37.2 & 37.6 & 56.95 \\
DARE-TIES                     & 71.6 & 65.6 & \textbf{82.4} & 65.2 & 72.0 & 34.8 & 34.4 & 38.0 & 58.00 \\
SCE-Merging                   & 78.0 & 81.6 & 80.0 & 68.8 & 77.2 & 32.0 & 60.4 & \textbf{43.6} & 65.20 \\
Fixed Layer-Swapping          & \textbf{80.0} & 78.8 & 76.8 & 69.6 & 78.8 & 36.8 & 60.0 & 40.0 & 65.10 \\
\midrule
\textbf{Typo-SCE v3 (Ours, \#1)} & 78.0 & \textbf{84.0} & 79.2 & 69.2 & 76.8 & \textbf{38.0} & 62.4 & 43.2 & \textbf{66.35} \\
\textbf{Diag-SCE (Ours, \#2)}    & 76.8 & 82.8 & 79.6 & \textbf{71.6} & 75.6 & 35.2 & \textbf{63.2} & 43.2 & \textbf{66.00} \\
\textbf{Diag-SCE-Norm (Ours)}    & 78.8 & 78.8 & 80.0 & 68.4 & \textbf{79.2} & 34.4 & 62.0 & 42.0 & \textbf{65.45} \\
\bottomrule
\end{tabular}
\caption{Complete 8-language MGSM exact-match accuracy (\%, $n=250$/lang) on \texttt{Qwen3-8B-Base} with Wikipedia language experts.}
\label{tab:main_qwen_wiki}
\end{table*}

\subsection{\texttt{Qwen3-8B-Base} with Wikipedia Language Experts}
Table~\ref{tab:main_qwen_wiki} details all eight MGSM languages on \texttt{Qwen3-8B-Base} using Wikipedia continual-pretraining language experts. Uniform baselines (Task Arithmetic, TIES, DARE-TIES) suffer dramatic language-specific collapses---most severely on high-fertility Bengali ($-33.2$ points under Task Arithmetic) and Russian ($-16.8$ points under TIES). By contrast, \texttt{Typo-SCE v3} ($66.35\%$), \texttt{Diag-SCE} ($66.00\%$), and \texttt{Diag-SCE-Norm} ($65.45\%$) all outperform every published merging baseline, with particularly clear gains on Swahili ($38.0\%$ vs.\ $32.0\%$ for SCE), Russian ($84.0\%$), Japanese ($71.6\%$), and Bengali ($63.2\%$). Notably, fixed Layer Swapping loses $4.0$ points on well-tokenized Mandarin ($76.8\%$ vs.\ $80.8\%$ \texttt{task\_only}) because hard outer-layer substitution discards useful task calibration even when the two experts are already aligned.

\subsection{Cross-Family Replication on \texttt{IBM Granite-4.2-8B}}
To verify that our findings generalize beyond the Qwen3 architecture, Table~\ref{tab:granite_full} evaluates four maximally contrasting languages (\texttt{de, sw, bn, te}) on 40-layer \texttt{IBM Granite-4.2-8B}. Here, fixed Layer Swapping fails severely across every language ($35.40\%$ average, $7.5$ points below \texttt{task\_only}), confirming that hard layer boundaries do not transfer reliably across model families. In contrast, \texttt{Diag-SCE} ($44.90\%$) beats \texttt{task\_only} on all four languages by $+2.00$ points on average, and norm-stabilized \texttt{Diag-SCE-Norm} ranks second at $44.60\%$ while achieving the highest Bengali score ($46.8\%$).

\begin{table}[H]
\centering
\resizebox{\columnwidth}{!}{%
\begin{tabular}{lccccc}
\toprule
\textbf{Method (\texttt{Granite-4.2-8B})} & \texttt{de} & \texttt{sw} & \texttt{bn} & \texttt{te} & \textbf{Avg.} \\
\midrule
Base              & 10.4 & 5.2  & 6.0  & 4.8  & 6.60 \\
Task Only (\texttt{en}) & 73.6 & 21.6 & 43.6 & 32.8 & 42.90 \\
\midrule
Layer-Swap        & 64.0 & 19.6 & 32.0 & 26.0 & 35.40 \\
Task Arith.       & 71.2 & 20.8 & 36.0 & 20.4 & 37.10 \\
DARE-TIES         & 70.8 & \textbf{24.0} & 36.0 & 25.2 & 39.00 \\
TIES              & 72.8 & 23.2 & 41.6 & 26.4 & 41.00 \\
SCE               & 74.0 & 21.6 & 46.4 & 30.4 & 43.10 \\
\midrule
\textbf{Typo-SCE v3} & 75.2 & 20.8 & 43.2 & \textbf{34.0} & 43.30 \\
\textbf{Diag-SCE (\#1)} & \textbf{76.8} & 23.2 & 45.6 & \textbf{34.0} & \textbf{44.90} \\
\textbf{Diag-SCE-Norm (\#2)} & 75.6 & 23.2 & \textbf{46.8} & 32.8 & \textbf{44.60} \\
\bottomrule
\end{tabular}}
\caption{Cross-family MGSM accuracy (\%, $n=250$/lang) on 40-layer \texttt{IBM Granite-4.2-8B}.}
\label{tab:granite_full}
\end{table}

\subsection{Third Model Family: \texttt{allenai/Olmo-3-1025-7B} (English-Centric Boundary)}
To test generalization across a third independent architecture and tokenizer (32 layers, 100k BPE, Dolma~3; \citealp{olmo2025olmo3}), Table~\ref{tab:olmo3_full} replicates the four-language cross-family benchmark (\texttt{de, sw, bn, te}) across all 15 methods. Diagnostics confirm the Tripartite Depth Law's core asymmetry on \texttt{OLMo-3-7B}: Zone~2 stays strictly positive ($4/4$) and exceeds Zone~3 on $4/4$ languages (\texttt{de} $+4.43 > +3.29$, \texttt{sw} $+3.42 > -1.14$, \texttt{bn} $+0.90 > +0.20$, \texttt{te} $+2.47 > +1.28 \times 10^{-3}$), overall cosine drops with fertility ($1.58\times \to +4.97$ vs.\ $5.83\times \to +1.86$), and MLP SCR exceeds attention on $3/4$ languages, while OLMo-3's post-norm design keeps Zone~1 elevated. Because \texttt{OLMo-3-7B} is strongly English-centric (\texttt{sw/bn/te} base accuracy $3.2\%$--$7.2\%$) and task deltas already dominate in norm ($\text{NR}=1.35$--$1.69$), variance-weighted \texttt{SCE} and \texttt{SCE-Norm} tie for first ($15.00\%$, exceeding \texttt{task\_only} $14.40\%$) closely followed by \texttt{Diag-SCE} ($14.90\%$), while \texttt{Diag-SCE-Rel} ($13.90\%$) and \texttt{Diag-SCE-Norm} ($13.80\%$) still outperform Task Arithmetic, TIES, DARE-TIES, and Layer Swapping ($11.80\%$--$13.20\%$).

\begin{table}[H]
\centering
\resizebox{\columnwidth}{!}{%
\begin{tabular}{lccccc}
\toprule
\textbf{Method (\texttt{OLMo-3-7B})} & \texttt{de} & \texttt{sw} & \texttt{bn} & \texttt{te} & \textbf{Avg.} \\
\midrule
Base                  & 20.0 & 7.2  & 4.4 & 3.2 & 8.70 \\
Task Only (\texttt{en}) & 43.6 & 4.0 & \textbf{7.6} & 2.4 & 14.40 \\
\midrule
Layer-Swap            & 38.0 & 3.6  & 3.2 & 2.4 & 11.80 \\
DARE-TIES             & 38.4 & 6.8  & 2.8 & 2.4 & 12.60 \\
TIES                  & 40.4 & 6.0  & 2.4 & 2.4 & 12.80 \\
Task Arith.           & 40.0 & \textbf{9.2} & 2.4 & 1.2 & 13.20 \\
SCE                   & 42.8 & 7.2  & 6.0 & \textbf{4.0} & \textbf{15.00} \\
\midrule
\textbf{\texttt{SCE-Norm} (\#1)} & 42.8 & 7.2 & 6.0 & \textbf{4.0} & \textbf{15.00} \\
\textbf{Diag-SCE (\#2)} & 42.8 & 6.4 & \textbf{7.6} & 2.8 & 14.90 \\
\textbf{Typo-SCE v3}  & 42.4 & 5.6  & 6.0 & 2.8 & 14.20 \\
\textit{Static Trip. ($k{=}0/0.5$)} & 41.6/\textbf{43.6} & 5.6 & 5.6/4.4 & 3.6/2.8 & 14.10 \\
\textbf{Diag-SCE-Rel} & 42.0 & 6.8  & 5.2 & 1.6 & 13.90 \\
\textbf{Diag-SCE-Norm}& 42.8 & 6.0  & 4.0 & 2.4 & 13.80 \\
\bottomrule
\end{tabular}}
\caption{Third-family MGSM accuracy (\%, $n=250$/lang) on 32-layer English-centric \texttt{allenai/Olmo-3-1025-7B}.}
\label{tab:olmo3_full}
\end{table}

\begin{table*}[t]
\centering
\footnotesize
\setlength{\tabcolsep}{4.2pt}
\begin{tabular}{lcccccccc}
\toprule
\textbf{Method (\texttt{Qwen3-8B} Aya)} & \texttt{ru} {\scriptsize(1.15)} & \texttt{zh} {\scriptsize(0.90)} & \texttt{ja} {\scriptsize(1.20)} & \texttt{sw} {\scriptsize(1.02)} & \texttt{bn} {\scriptsize(2.25)} & \texttt{te} {\scriptsize(2.22)} & \textbf{Aya Avg.} & \textbf{Wiki Avg.} \\
\midrule
Task Only (\texttt{en})  & 82.4 & 80.8 & 70.4 & 34.4 & 64.0 & 44.4 & 62.73 & 62.73 \\
Lang Only (Aya)          & 54.4 & 40.4 & 31.6 & 18.8 & 49.6 & 30.8 & 37.60 & 7.80 \\
\midrule
Task Arith.              & 75.2 & 77.2 & 52.4 & 34.0 & 56.4 & 45.2 & 56.73 & 53.07 \\
TIES                     & 76.8 & 67.2 & 55.6 & 29.2 & 58.4 & 41.2 & 54.73 & 52.27 \\
DARE-TIES                & 75.6 & 73.2 & 58.0 & 31.6 & 61.6 & \textbf{46.0} & 57.67 & 53.40 \\
SCE                      & 78.8 & 60.8 & 69.2 & 30.0 & 62.8 & 43.2 & 57.47 & 61.07 \\
Layer-Swap               & \textbf{80.8} & 78.8 & \textbf{71.2} & 34.0 & 61.2 & 43.2 & 61.53 & 60.33 \\
\midrule
\textbf{Typo-SCE v3}     & 78.8 & 66.8 & 68.0 & 30.0 & 60.0 & 44.4 & 58.00 & \textbf{62.67} \\
\textbf{Diag-SCE}        & 78.4 & 61.2 & 69.6 & 31.6 & \textbf{63.2} & 45.2 & 58.20 & 62.60 \\
\textbf{Diag-SCE-Norm (\#1)} & 80.4 & \textbf{80.4} & 69.2 & \textbf{35.2} & 61.2 & 44.0 & \textbf{61.73} & 60.93 \\
\bottomrule
\end{tabular}
\caption{Per-language MGSM accuracy (\%, $n=250$/lang) on \texttt{Qwen3-8B-Base} with Aya instruction-aligned language experts (task/lang norm ratio in parentheses) versus the matched six-language Wikipedia average.}
\label{tab:aya_full}
\end{table*}

\begin{figure*}[t]
\centering
\includegraphics[width=0.82\textwidth]{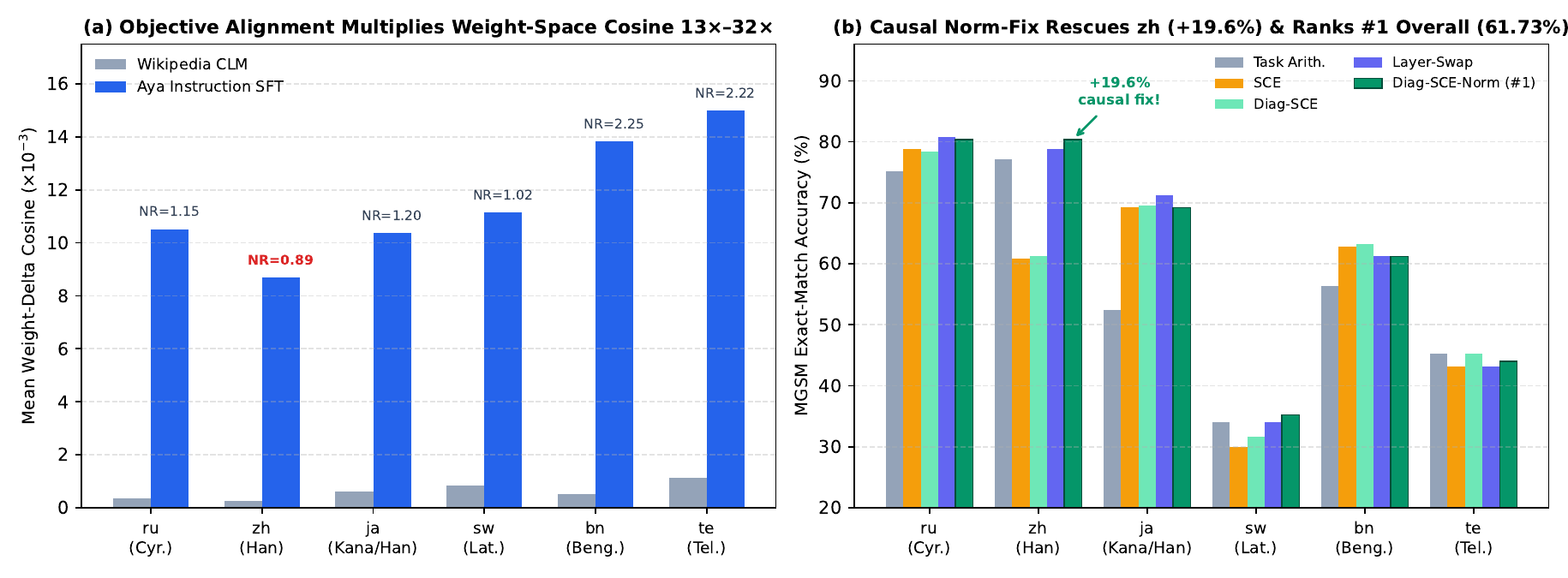}
\caption{Aya vs.\ Wikipedia weight-space comparison: \textbf{(a)} aligning QA objectives increases mean delta cosine $13\times$--$32\times$ while lowering task/lang norm ratio to $0.90$ on Mandarin (\texttt{zh}); \textbf{(b)} \texttt{Diag-SCE-Norm} causally eliminates SCE's $-18\%$ norm hijack on \texttt{zh} ($+19.6\%$ rescue to $80.4\%$) and ranks first overall ($61.73\%$).}
\label{fig:aya_vs_wiki}
\end{figure*}

\subsection{Aya Instruction-Aligned Language Experts}
\label{app:aya_detail}
Table~\ref{tab:aya_full} and Figure~\ref{fig:aya_vs_wiki} compare Wikipedia CLM experts against human-curated Aya instruction experts \citep{singh2024aya} across six languages on \texttt{Qwen3-8B-Base}. Notice the tight relationship between task-to-language norm ratio (in parentheses) and unnormalized SCE performance: whenever $\text{NR} > 2.0$ (Bengali $2.25$, Telugu $2.22$), \texttt{Diag-SCE} leads; whenever $\text{NR}$ nears or drops below $1.0$ (Mandarin $0.90$, Swahili $1.02$), unnormalized SCE is hijacked by the larger-norm language adapter. Despite identical 400k-token budgets, Aya Mandarin develops a larger L2 norm than English GSM8K, so squared-variance weighting hands $56\%$ of the merge weight to the weaker language adapter ($40.4\%$ vs.\ $80.8\%$). Capping $\|\Delta\theta_{\text{lang}}\| \le \|\Delta\theta_{\text{task}}\|$ in \texttt{Diag-SCE-Norm} removes this failure immediately, raising Mandarin to $80.4\%$, lifting Swahili past \texttt{task\_only} ($35.2\%$), and ranking first overall ($61.73\%$).

\section{Cross-Task XCOPA and Controlled Zone Ablations}
\label{app:xcopa_ablation}

\subsection{Discriminative Commonsense Reasoning (XCOPA)}
Table~\ref{tab:xcopa_full} evaluates five XCOPA languages (\texttt{zh, tr, th, sw, qu}) using an English COPA task expert merged with Wikipedia language experts. Unlike generative multi-step arithmetic, two-choice log-likelihood directly rewards target-language fluency: every merging baseline beats \texttt{task\_only} ($62.28\%$). Fixed Layer Swapping achieves the strongest overall average ($63.84\%$) via gains on distant targets (\texttt{tr, sw, qu}), but loses $3.0$ points on well-aligned Mandarin compared to zero-threshold \texttt{Diag-SCE-Rel} ($83.6\%$, highest overall on \texttt{zh}). Both \texttt{Diag-SCE-Rel} ($63.64\%$) and \texttt{Diag-SCE-Norm} ($63.48\%$) outperform all uniform baselines without hard layer cutoffs.

\begin{table}[H]
\centering
\footnotesize
\setlength{\tabcolsep}{3.5pt}
\begin{tabular}{lcccccc}
\toprule
\textbf{Method (XCOPA)} & \texttt{zh} & \texttt{tr} & \texttt{th} & \texttt{sw} & \texttt{qu} & \textbf{Avg.} \\
\midrule
Base              & 69.2 & 57.0 & 59.4 & 50.0 & 49.8 & 57.08 \\
Task Only         & 80.4 & 65.4 & 63.4 & 51.0 & 51.2 & 62.28 \\
\midrule
Task Arith.       & 81.4 & 66.0 & 64.0 & 53.0 & 51.2 & 63.12 \\
TIES              & 81.4 & 66.2 & 63.6 & 52.4 & 51.4 & 63.00 \\
DARE-TIES         & 81.6 & 66.2 & \textbf{64.6} & 52.4 & 51.4 & 63.24 \\
SCE               & 83.4 & 66.8 & 63.6 & 50.4 & 52.0 & 63.24 \\
Layer-Swap        & 80.6 & \textbf{67.4} & \textbf{64.6} & \textbf{53.6} & \textbf{53.0} & \textbf{63.84} \\
\midrule
\textbf{Typo-SCE} & 83.2 & 66.8 & 63.0 & 51.4 & 51.8 & 63.24 \\
\textbf{Diag-SCE} & 83.2 & 66.4 & 63.0 & 51.4 & 52.2 & 63.24 \\
\textbf{SCE-Norm} & 83.4 & 66.8 & 63.6 & 51.0 & 51.8 & 63.32 \\
\textbf{Diag-SCE-Norm} & 83.2 & 67.2 & 62.8 & 52.2 & 52.0 & 63.48 \\
\textbf{Diag-SCE-Rel}  & \textbf{83.6} & 66.6 & 63.0 & 52.4 & 52.6 & 63.64 \\
\bottomrule
\end{tabular}
\caption{Five-language XCOPA commonsense reasoning accuracy (\%, $n=500$/lang) on \texttt{Qwen3-8B-Base}.}
\label{tab:xcopa_full}
\end{table}

\subsection{Tripartite Depth-Zone Ablations}
To isolate the contribution of each depth zone, Table~\ref{tab:ablation_full} turns off early-zone (\texttt{NoEarly}), middle-zone (\texttt{NoMid}), and upper-zone (\texttt{NoUpper}) modulation one at a time across seven \texttt{Qwen3-8B-Base} languages, and additionally tests replacing hardcoded script scores with measured parallel tokenizer fertility (\texttt{Typo-Fert}). Every zone adds measurable value: full \texttt{Typo-SCE v3} ($64.86\%$) strictly outperforms all three single-zone ablations as well as uniform SCE ($63.49\%$), while \texttt{Typo-Fert} lifts Russian ($84.4\%$) and Japanese ($70.0\%$).

\begin{table}[H]
\centering
\resizebox{\columnwidth}{!}{%
\begin{tabular}{lcccccccc}
\toprule
\textbf{Ablation (\texttt{Qwen3-8B})} & \texttt{de} & \texttt{ru} & \texttt{zh} & \texttt{ja} & \texttt{sw} & \texttt{bn} & \texttt{te} & \textbf{Avg.} \\
\midrule
Uniform SCE (base) & \textbf{78.0} & 81.6 & 80.0 & 68.8 & 32.0 & 60.4 & 43.6 & 63.49 \\
\texttt{NoEarly} (drop Z1) & \textbf{78.0} & 83.2 & 78.4 & 68.8 & 34.4 & 62.0 & 42.0 & 63.83 \\
\texttt{NoMid} (drop Z2)   & \textbf{78.0} & 82.4 & \textbf{80.4} & 69.6 & 34.8 & \textbf{62.4} & \textbf{44.0} & 64.51 \\
\texttt{NoUpper} (drop Z3) & \textbf{78.0} & 84.0 & 79.2 & 69.6 & 36.4 & 59.6 & \textbf{44.0} & 64.40 \\
\texttt{Typo-Fert} (fert.) & 77.6 & \textbf{84.4} & 79.6 & \textbf{70.0} & 34.0 & 61.6 & 43.6 & 64.40 \\
\textbf{Full \texttt{Typo-SCE v3}} & \textbf{78.0} & 84.0 & 79.2 & 69.2 & \textbf{38.0} & \textbf{62.4} & 43.2 & \textbf{64.86} \\
\bottomrule
\end{tabular}}
\caption{Controlled seven-language tripartite zone ablation on \texttt{Qwen3-8B-Base} MGSM ($n=250$/lang). Removing any single zone degrades overall performance.}
\label{tab:ablation_full}
\end{table}

\begin{figure*}[t]
\centering
\includegraphics[width=0.92\textwidth]{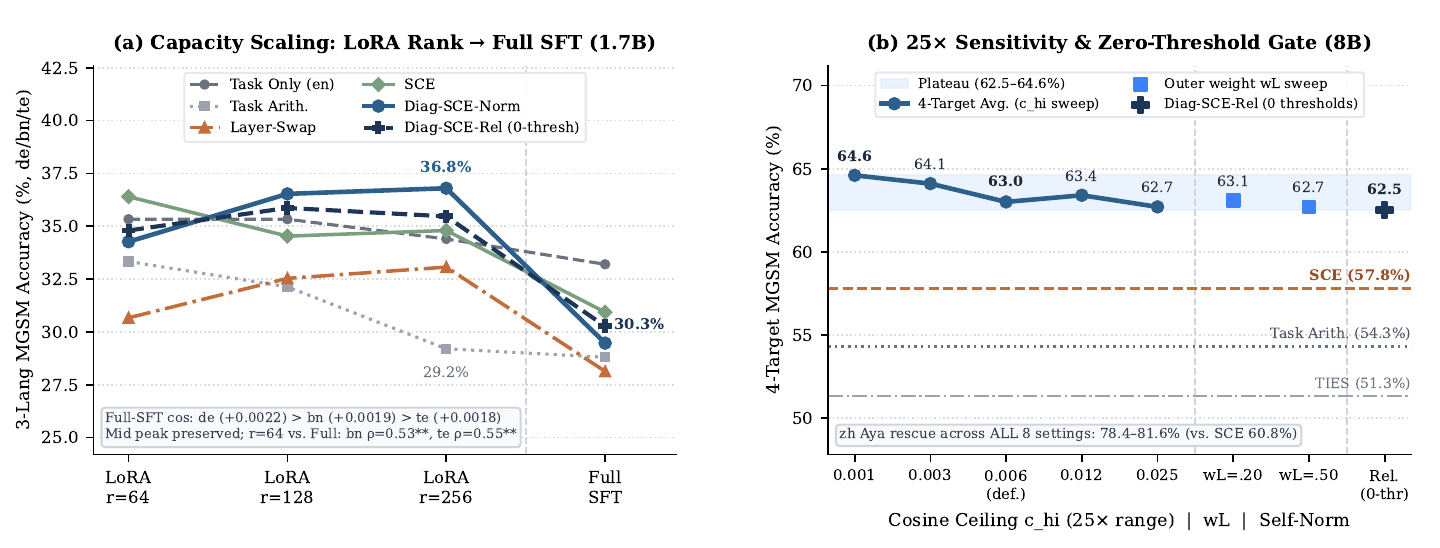}
\caption{\textbf{(a)} Capacity scaling from LoRA ($r=64, 128, 256$) to Full \texttt{bf16} SFT on \texttt{Qwen3-1.7B-Base} (3-lang average: \texttt{de, bn, te}, $n=250$/lang): naive Task Arithmetic degrades monotonically with rank while \texttt{Diag-SCE-Norm}/\texttt{Rel} rise to $36.8\%$ at $r=256$ and preserve top stability on Full SFT alongside the exact cross-language cosine ordering (\texttt{de} $>$ \texttt{bn} $>$ \texttt{te}). \textbf{(b)} 25$\times$ cosine-threshold sensitivity sweep ($c_{\text{hi}} \in [0.001, 0.025]$), outer-weight sweep ($w_L \in [0.20, 0.50]$), and zero-threshold \texttt{Diag-SCE-Rel} across four contrasting 8B targets (\texttt{de, sw, bn} Wiki + \texttt{zh} Aya): every setting remains on a flat $62.5\%$--$64.6\%$ plateau far above SCE ($57.8\%$) and rescues \texttt{zh} Aya ($78.4\%$--$81.6\%$).}
\label{fig:phase9}
\end{figure*}

\section{Fine-Grained Linguistic Error Analysis}
\label{app:h4_detail}
To inspect how parameter interference surfaces in generated text, we evaluate MultiBLiMP minimal pairs ($n=500$ per language; \citealp{jumelet2026multiblimp}) and character-level Unicode script retention across 80 MGSM outputs per language on all six non-Latin scripts. We flag an output as a full English code-switch (\texttt{CS\%}) when over 50\% of its alphabetic characters are Latin script. Table~\ref{tab:h4_full} reports German and Turkish MultiBLiMP alongside Bengali and Telugu. On lower-fertility scripts (\texttt{ja, ru, th}), all methods keep 98--99\% target-script characters with 0\% code-switching (\texttt{zh} 95.9--99\% with $\le 1.2\%$ CS). On Bengali and Telugu, uniform blending induces 1.2--6.2\% English code-switching, whereas outer-layer protection eliminates code-switching under Layer Swapping ($0.0\%$) and under \texttt{Diag-SCE-Norm}/\texttt{Diag-SCE-Rel} on Telugu ($0.0\%$, $97.6\%$ script), while \texttt{Diag-SCE-Norm} cuts Bengali code-switching $5\times$ ($6.2\% \to 1.2\%$) and lifts Turkish MultiBLiMP to $73.8\%$.

\begin{table}[H]
\centering
\resizebox{\columnwidth}{!}{%
\begin{tabular}{lcccccc}
\toprule
\textbf{Method (\texttt{Qwen3-8B})} & \textbf{BLiMP \texttt{de}} & \textbf{BLiMP \texttt{tr}} & \textbf{Scr \texttt{bn}} & \textbf{CS \texttt{bn}} & \textbf{Scr \texttt{te}} & \textbf{CS \texttt{te}} \\
\midrule
Task Only (\texttt{en}) & 95.8 & 72.8 & 98.7 & 0.0 & 97.0 & 0.0 \\
Task Arithmetic         & 96.6 & 74.2 & 93.0 & 1.2 & 89.3 & 2.5 \\
TIES-Merging            & 96.2 & 73.4 & 90.5 & 1.2 & 90.8 & 3.8 \\
SCE-Merging             & 95.6 & 73.2 & 92.8 & 6.2 & 93.2 & 3.8 \\
Fixed Layer-Swapping    & \textbf{96.8} & \textbf{74.8} & \textbf{99.0} & \textbf{0.0} & \textbf{98.7} & \textbf{0.0} \\
\midrule
\textbf{Typo-SCE v3}    & 95.4 & 73.4 & 93.4 & 5.0 & 89.8 & 5.0 \\
\textbf{Diag-SCE}       & 95.4 & 73.2 & 93.3 & 5.0 & 93.0 & 3.8 \\
\textbf{SCE-Norm}       & 95.6 & 73.2 & 92.8 & 6.2 & 93.2 & 3.8 \\
\textbf{Diag-SCE-Norm}  & 95.8 & 73.8 & 95.7 & 1.2 & 97.6 & \textbf{0.0} \\
\textbf{Diag-SCE-Rel}   & 95.4 & 73.4 & 93.2 & 3.8 & 97.2 & \textbf{0.0} \\
\bottomrule
\end{tabular}}
\caption{MultiBLiMP morphosyntactic accuracy (\%, $n=500$/lang) and MGSM target-script retention (\textbf{Scr}) / English code-switching (\textbf{CS\%}, $n=80$/lang) on high-fertility Bengali ($4.22\times$) and Telugu ($6.28\times$).}
\label{tab:h4_full}
\end{table}

\paragraph{UniMorph 4.0 Probing Protocol and Complete Breakdown.}
In Section~\ref{sec:linguistic_probing}, our UniMorph 4.0 probe covers 1.32M paradigm cells across six languages (\texttt{de, ru, tr, bn, te, qu}). For each language, we partition lemmas cleanly into a 5-shot demonstration pool and held-out evaluation lemmas so no stem overlaps between prompt and test. Within held-out lemmas, we split forms evenly into Low- and High-Complexity strata ($n=120$ each) by combined morphological feature count and lemma-to-form Levenshtein distance. Mean inflectional subword expansion rises sharply with morphological synthesis: under 0.5 tokens on German and Russian, compared to $+2.16$ on Turkish ($\rho=0.57$), $+3.50$ on Bengali ($\rho=0.53$), $+4.00$ on Quechua ($\rho=0.77$), and $+5.47$ on Telugu. Exact Match evaluates greedy reinflection; Bits-per-Character (BPC) measures teacher-forced negative log-likelihood in bits divided by the gold form's character length \citep{cotterell2018hard}. Table~\ref{tab:unimorph_full} reports the complete per-language results across all 12 methods.

\begin{table*}[t]
\centering
\renewcommand{\arraystretch}{0.83}
\resizebox{\textwidth}{!}{%
\begin{tabular}{lcccccccccc}
\toprule
\textbf{Method (\texttt{Qwen3-8B}, UniMorph 4.0)} & \texttt{de} {\scriptsize(11.4)} & \texttt{ru} {\scriptsize(16.3)} & \texttt{bn} {\scriptsize(29.7)} & \texttt{te} {\scriptsize(12.2)} & \texttt{tr} {\scriptsize(82.5)} & \texttt{qu} {\scriptsize(178.9)} & \textbf{Avg. EM} & \textbf{Hi-EM} & \textbf{Avg. BPC$\downarrow$} & \textbf{Hi-BPC$\downarrow$} \\
\midrule
Task Expert Only (\texttt{en})  & 70.0 & 65.0 & 29.3 & 59.6 & \textbf{37.5} & \textbf{5.8} & 44.54 & 29.56 & 0.6325 & 0.8532 \\
Lang Expert Only (Wiki)         & 69.2 & 65.4 & 29.4 & 62.1 & 34.2 & 3.8 & 44.01 & 30.44 & 0.6123 & 0.8095 \\
\midrule
Task Arithmetic                 & 70.0 & \textbf{66.2} & 29.4 & 61.5 & 35.8 & 4.6 & 44.59 & 29.89 & \textbf{0.6123} & \textbf{0.8187} \\
TIES-Merging                    & 69.6 & 65.4 & 27.5 & 60.9 & 35.0 & 5.4 & 43.97 & 29.42 & 0.6139 & 0.8229 \\
DARE-TIES                       & 68.8 & 65.4 & 28.4 & 59.6 & 35.8 & 4.2 & 43.70 & 28.72 & 0.6147 & 0.8222 \\
SCE-Merging                     & 69.6 & 64.6 & 26.6 & 60.9 & 37.1 & \textbf{5.8} & 44.10 & 30.11 & 0.6230 & 0.8393 \\
Fixed Layer-Swapping            & 70.0 & 65.4 & \textbf{31.1} & \textbf{62.7} & 35.0 & 5.4 & \textbf{44.94} & \textbf{30.25} & 0.6169 & 0.8250 \\
\midrule
\textbf{Typo-SCE v3 (Ours)}     & 69.6 & 64.6 & 25.8 & 60.9 & 37.1 & 5.4 & 43.88 & 29.97 & 0.6215 & 0.8366 \\
\textbf{Diag-SCE (Ours)}        & 69.6 & 63.7 & 25.8 & 60.9 & \textbf{37.5} & 5.4 & 43.81 & 29.97 & 0.6226 & 0.8384 \\
\textbf{SCE-Norm (Ours)}        & 69.6 & 64.6 & 26.6 & 60.9 & 37.1 & 5.4 & 44.03 & 30.11 & 0.6231 & 0.8394 \\
\textbf{Diag-SCE-Norm (Ours)}   & \textbf{70.4} & 65.0 & 25.8 & 61.5 & 37.1 & 5.0 & 44.12 & 29.83 & 0.6222 & 0.8377 \\
\textbf{Diag-SCE-Rel (0-Thr)}   & \textbf{70.4} & 65.0 & 25.8 & 61.5 & 37.1 & 5.0 & 44.12 & \textbf{30.25} & 0.6225 & 0.8384 \\
\bottomrule
\end{tabular}}
\caption{Complete per-language UniMorph 4.0 lemma-disjoint 5-shot reinflection Exact Match (\%) and teacher-forced Bits-per-Character (BPC$\downarrow$) across six typologically contrasting languages (mean paradigm size in parentheses; $n=240$/lang split evenly into Low and High complexity).}
\label{tab:unimorph_full}
\end{table*}

\section{Capacity Scaling and Hyperparameter Sensitivity}
\label{app:phase9}

This appendix details two robustness studies directly validating (1) generalization from low-rank adapters to full-parameter fine-tuning and (2) invariance to cosine gating thresholds.

\subsection{From LoRA Rank to Full-Parameter Fine-Tuning}
To test whether our weight-space diagnostics and merging methods apply beyond rank-64 LoRA, we trained matched 400k-token task and language experts across four capacity regimes---LoRA $r=64$, $r=128$, $r=256$ ($\alpha=2r$, lr $10^{-4}$), and Full \texttt{bf16} SFT (lr $2\times 10^{-5}$, merging all updated parameters including embeddings and norms)---on \texttt{Qwen3-1.7B-Base} across German ($1.34\times$), Bengali ($4.22\times$), and Telugu ($6.28\times$).

Table~\ref{tab:rank_scaling} and Figure~\ref{fig:phase9}a show three clear findings. First, under Full SFT, the macroscopic Tripartite Depth Law holds intact: middle-layer cosine peaks above early and upper layers (\texttt{de} $+0.00273$, \texttt{bn} $+0.00202$, \texttt{te} $+0.00187$), mean cosine preserves the exact cross-language fertility ordering (\texttt{de} $+0.00224 >$ \texttt{bn} $+0.00189 >$ \texttt{te} $+0.00176$), and 28-layer curves from $r=64$ correlate significantly with Full SFT on high-fertility Bengali ($\rho=0.533, p=0.0035$) and Telugu ($\rho=0.553, p=0.0023$). Second, as LoRA rank rises from $64$ to $256$, uniform Task Arithmetic degrades steadily ($33.33\% \to 29.20\%$), whereas \texttt{Diag-SCE-Norm} and \texttt{Diag-SCE-Rel} gain accuracy ($36.53\%$ at $r=128$, $36.80\%$ at $r=256$), beating \texttt{task\_only} by up to $+2.40$ points. Third, on Full SFT checkpoints, fixed Layer Swapping ($28.13\%$) and Task Arithmetic ($28.80\%$) suffer the steepest drops, while SCE ($30.93\%$) and zero-threshold \texttt{Diag-SCE-Rel} ($30.27\%$) lead merging and beat \texttt{task\_only} on Bengali ($32.4\%$ vs.\ $30.8\%$). Candidly, per-layer correlation against Full SFT is higher at $r=64$ than at $r=256$ ($\rho=0.55$ vs.\ $0.28$ on \texttt{te}), reflecting higher optimization variance when hundreds of millions of parameters are updated on a fixed 400k-token budget.

\begin{table}[H]
\centering
\resizebox{\columnwidth}{!}{%
\begin{tabular}{lcccccc}
\toprule
\textbf{Capacity} & \textbf{TaskOnly} & \textbf{TA} & \textbf{L-Swap} & \textbf{SCE} & \textbf{D-Norm} & \textbf{D-Rel} \\
\midrule
LoRA $r=64$  & 35.33 & 33.33 & 30.67 & \textbf{36.40} & 34.27 & 34.80 \\
LoRA $r=128$ & 35.33 & 32.13 & 32.53 & 34.53 & \textbf{36.53} & 35.87 \\
LoRA $r=256$ & 34.40 & 29.20 & 33.07 & 34.80 & \textbf{36.80} & 35.47 \\
Full SFT     & 33.20 & 28.80 & 28.13 & \textbf{30.93} & 29.47 & 30.27 \\
\bottomrule
\end{tabular}}
\caption{Three-language MGSM accuracy (\%, \texttt{de/bn/te}, $n=250$/lang) on \texttt{Qwen3-1.7B-Base} across LoRA rank $64 \to 256$ and Full \texttt{bf16} SFT.}
\label{tab:rank_scaling}
\end{table}

\subsection{Hyperparameter Non-Fragility and Zero-Threshold Gating}
Because layer weight deltas live in high-dimensional subspaces ($d_{\text{eff}} \sim 10^5$--$10^6$), concentration of measure places random cosine fluctuations at $\sigma \sim 1/\sqrt{d_{\text{eff}}} \approx 10^{-3}$. To test whether our gating constants are fragile, Table~\ref{tab:sensitivity} and Figure~\ref{fig:phase9}b sweep the cosine ceiling $c_{\text{hi}}$ across a $25\times$ range ($0.001$--$0.025$) and outer weight $w_L \in [0.20, 0.50]$ across four maximally contrasting 8B targets (\texttt{de}, \texttt{sw}, \texttt{bn} Wiki and \texttt{zh} Aya). Performance stays remarkably flat across all eight configurations ($62.5\%$--$64.6\%$, std $0.72\%$), exceeding SCE ($57.8\%$) by $+4.7$ to $+6.8$ points and rescuing \texttt{zh} Aya ($78.4\%$--$81.6\%$ vs.\ SCE $60.8\%$) at every setting. Moreover, lower ceilings ($0.001$--$0.003$) score slightly higher than our fixed default ($0.006$), confirming the default was not cherry-picked. Finally, eliminating all cosine constants via \texttt{Diag-SCE-Rel} achieves $59.40\%$ across all 18 8B evaluations (Table~\ref{tab:grand_18}; $65.15\%$ Wiki, $44.40\%$ Granite, $61.73\%$ Aya), confirming that performance stems from the tripartite depth structure and norm cap rather than tuned thresholds.

\begin{table}[H]
\centering
\resizebox{\columnwidth}{!}{%
\begin{tabular}{lccccc}
\toprule
\textbf{Setting (\texttt{Qwen3-8B})} & \texttt{de} {\scriptsize(W)} & \texttt{sw} {\scriptsize(W)} & \texttt{bn} {\scriptsize(W)} & \texttt{zh} {\scriptsize(Aya)} & \textbf{4-Avg.} \\
\midrule
Baseline: TIES           & 69.6 & 31.2 & 37.2 & 67.2 & 51.30 \\
Baseline: Task Arith.    & 75.2 & 34.0 & 30.8 & 77.2 & 54.30 \\
Baseline: SCE            & 78.0 & 32.0 & 60.4 & 60.8 & 57.80 \\
\midrule
$c_{\text{hi}}=0.001$    & 78.0 & 34.8 & \textbf{64.4} & 81.2 & \textbf{64.60} \\
$c_{\text{hi}}=0.003$    & 77.6 & \textbf{36.4} & 60.8 & \textbf{81.6} & 64.10 \\
$c_{\text{hi}}=0.006$ (default) & 75.6 & \textbf{36.4} & 60.8 & 79.2 & 63.00 \\
$c_{\text{hi}}=0.012$    & \textbf{78.8} & 35.2 & 61.2 & 78.4 & 63.40 \\
$c_{\text{hi}}=0.025$    & 76.4 & 34.4 & 59.6 & 80.4 & 62.70 \\
$w_L=0.20$               & 78.4 & 32.4 & 62.0 & 79.6 & 63.10 \\
$w_L=0.50$               & \textbf{78.8} & 33.6 & 58.4 & 80.0 & 62.70 \\
\textbf{\texttt{Diag-SCE-Rel} (0-thr)} & 78.0 & 32.0 & 59.6 & 80.4 & 62.50 \\
\bottomrule
\end{tabular}}
\caption{Hyperparameter sensitivity sweep across a $25\times$ cosine-ceiling range, outer weight $w_L$, and zero-threshold \texttt{Diag-SCE-Rel} on four contrasting \texttt{Qwen3-8B-Base} targets ($n=250$/lang).}
\label{tab:sensitivity}
\end{table}

\paragraph{Full 22-Evaluation Component Disentanglement.}
To separate the exact contribution of norm capping, soft tripartite depth priors, and live cosine gating across all three model families, Table~\ref{tab:comp_ablation} evaluates three intermediate ablations across all 22 independent 7B--8B evaluations ($n=5{,}500$): \texttt{SCE-Norm} (per-matrix L2 norm cap inside uniform SCE, no zones or cosine gate), \texttt{Static Tripartite ($\tilde{\kappa}\equiv 0$)}, and \texttt{Static Tripartite ($\tilde{\kappa}\equiv 0.5$)}. Norm capping alone (\texttt{SCE-Norm}) delivers $+1.44$ points across all 22 evaluations ($51.38\%$, exact one-sided Wilcoxon $p=0.00488$, 14W/5T/3L vs.\ SCE) and $+1.76$ across the 18 multilingual-capable evaluations ($59.47\%$), ranking first overall across all 22 evaluations because it never over-weights weak outer-layer adapters on English-centric \texttt{OLMo-3-7B}. Adding soft tripartite priors closes the remaining \texttt{zh} Aya gap ($76.0\% \to 80.8\%$, lifting Aya from $60.93\%$ to $61.80\%$), raises XCOPA ($63.64\%$), and cuts high-fertility code-switching, while live cosine gating delivers top Granite stability ($44.60\%$) and top 18-eval multilingual accuracy ($59.58\%$; pairwise differences among norm-capped variants are non-significant, $p>0.37$).

\begin{table}[H]
\centering
\resizebox{\columnwidth}{!}{%
\begin{tabular}{lcccccc}
\toprule
\textbf{Variant (All 22 Evals)} & \textbf{Q8-W} & \textbf{Gran.} & \textbf{Aya} & \textbf{OLMo} & \textbf{18-Avg} & \textbf{22-Avg} \\
\midrule
Uniform SCE (base) & 65.20 & 43.10 & 57.47 & \textbf{15.00} & 57.71 & 49.95 \\
+ Norm Cap (\texttt{SCE-Norm}) & \textbf{66.05} & 44.10 & 60.93 & \textbf{15.00} & 59.47 & \textbf{51.38} \\
+ Static Trip.\ ($\tilde{\kappa}\equiv 0$) & 65.45 & 43.90 & \textbf{61.80} & 14.10 & 59.44 & 51.20 \\
+ Static Trip.\ ($\tilde{\kappa}\equiv 0.5$) & 65.70 & 44.30 & 60.93 & 14.10 & 59.36 & 51.13 \\
+ Zero-Thr (\texttt{Diag-SCE-Rel}) & 65.15 & 44.40 & 61.73 & 13.90 & 59.40 & 51.13 \\
+ Cos Gate (\texttt{Diag-SCE-Norm}) & 65.45 & \textbf{44.60} & 61.73 & 13.80 & \textbf{59.58} & 51.25 \\
\bottomrule
\end{tabular}}
\caption{Component disentanglement across all 22 independent 7B--8B MGSM evaluations ($n=5{,}500$), isolating per-matrix norm capping, static soft tripartite zones, and live cosine gating.}
\label{tab:comp_ablation}
\end{table}

\subsection{Large-Sample ($n=30$) Diagnostics and Cross-Family Audit}
To test the Tripartite Depth Law and static typological predictors at statistical scale, we expanded our diagnostic pool to $n=30$ languages on \texttt{Qwen3-1.7B-Base} spanning 15 families and 15 scripts (adding 22 400k-token Wikipedia LoRA $r=64$ experts beyond the 8 MGSM languages) and aligned parallel tokenizer fertility over 488 unique FLORES-200 passages from Belebele alongside official URIEL \texttt{lang2vec} distances (Table~\ref{tab:diag_30lang}). Two decisive conclusions emerge. First, the \textbf{Tripartite Depth Law} is universal across all 30 languages: Zone~2 cosine is strictly positive in 30/30 languages (mean $+2.12\pm 0.56\times 10^{-3}$), exceeds Zone~3 in 29/30 languages (one-sided Wilcoxon $p=1.86\times 10^{-9}$; Zone~3 mean $-0.63\times 10^{-3}$, negative in 20/30), exceeds Zone~1 in 24/30 ($p=3.14\times 10^{-5}$; mean $+0.63\times 10^{-3}$, with Layer~1 forming the sharpest early trough at $-2.70\times 10^{-3}$), and holds identically for Latin ($n=10$) and non-Latin ($n=20$) scripts (Mann--Whitney $p>0.49$ across all zones). Second, while model-intrinsic parallel fertility significantly tracks overall sign-conflict rate ($\rho=+0.363, p=0.0485$; cosine $\rho=-0.353, p=0.0557$, partial controlling for syntax $\rho=-0.347, p=0.0649$), \emph{static external URIEL distances attenuate to non-significance at $n=30$} (syntax vs.\ Zone~3 $\rho=-0.202, p=0.284$; featural $\rho=-0.168, p=0.374$; morphology $\rho=-0.0004, p=0.998$; partial controlling for fertility all $p>0.41$). This directly explains why external typological heuristics (\texttt{Typo-SCE}) underperform live weight-space diagnostics.

Auditing sublayer geometry across all regimes shows that feed-forward MLP blocks exhibit higher sign-conflict rates than self-attention in 100\% of \texttt{Granite-4.2-8B} (4/4), XCOPA (5/5), and post-trained controls (4/4), 3/4 \texttt{OLMo-3-7B} pairs, 5/6 Aya pairs, and 19/30 \texttt{Qwen3-1.7B-Base} pairs, equalizing near 0.50 on \texttt{Qwen3-8B-Base} Wiki (3/9). Auditing the nine \texttt{Qwen3-8B-Base} Wikipedia experts further reveals a scale-specific nuance: while Layer~0 preserves the fertility gradient (\texttt{de} $+1.74$, \texttt{ru} $+0.02$, \texttt{zh} $-0.47$, \texttt{sw} $-0.71$, \texttt{te} $-0.84$, \texttt{bn}/\texttt{tr} $-1.86 \times 10^{-3}$) and Zone~2 stays positive in 8/9 languages, Layer~1 exhibits massive outlier spikes (up to $+73.0\times 10^{-3}$ on \texttt{th} and $-13.6\times 10^{-3}$ on \texttt{ru}) that dominate unweighted 6-layer early-zone means at 8B scale.

\begin{table}[H]
\centering
\renewcommand{\arraystretch}{0.86}
\resizebox{\columnwidth}{!}{%
\begin{tabular}{lccccc}
\toprule
\textbf{Lang} & \textbf{Fert.} & \textbf{URIEL} & \textbf{Z1} & \textbf{Z2} & \textbf{Z3} \\
\midrule
\texttt{zh} & 1.06$\times$ & 0.29 & +2.72 & +2.72 & +0.99 \\
\texttt{vi} & 1.42$\times$ & 0.34 & +2.45 & +2.10 & $-$1.30 \\
\texttt{ja} & 1.44$\times$ & 0.50 & +1.93 & +2.56 & $-$0.89 \\
\texttt{he} & 1.48$\times$ & 0.25 & $-$2.30 & +1.40 & $-$1.15 \\
\texttt{id} & 1.54$\times$ & 0.27 & $-$1.24 & +2.64 & $-$2.31 \\
\texttt{de} & 1.56$\times$ & 0.10 & +2.09 & +2.26 & +0.81 \\
\texttt{tr} & 1.61$\times$ & 0.49 & +3.54 & +2.67 & $-$0.24 \\
\texttt{ar} & 1.63$\times$ & 0.36 & $-$1.04 & +2.97 & $-$1.06 \\
\texttt{ko} & 1.64$\times$ & 0.45 & +2.50 & +2.93 & $-$2.02 \\
\texttt{ru} & 1.76$\times$ & 0.19 & +1.86 & +1.60 & +1.90 \\
\texttt{eu} & 1.87$\times$ & 0.38 & +0.37 & +1.62 & $-$3.25 \\
\texttt{sw} & 1.93$\times$ & 0.53 & +0.17 & +1.39 & +0.69 \\
\texttt{fi} & 1.98$\times$ & 0.29 & +1.30 & +1.74 & +0.35 \\
\texttt{tl} & 2.03$\times$ & 0.39 & +1.64 & +2.14 & $-$0.69 \\
\texttt{hu} & 2.12$\times$ & 0.31 & $-$1.11 & +2.48 & $-$0.22 \\
\texttt{uk} & 2.51$\times$ & 0.15 & $-$0.30 & +2.13 & $-$2.26 \\
\texttt{th} & 2.57$\times$ & 0.36 & +1.13 & +2.37 & $-$0.38 \\
\texttt{fa} & 2.60$\times$ & 0.48 & $-$3.80 & +2.09 & $-$1.36 \\
\texttt{yo} & 2.68$\times$ & 0.40 & $-$1.51 & +1.67 & +1.36 \\
\texttt{am} & 4.14$\times$ & 0.41 & +2.54 & +2.11 & +0.90 \\
\texttt{hi} & 4.45$\times$ & 0.38 & $-$0.20 & +2.05 & +0.28 \\
\texttt{mr} & 4.63$\times$ & 0.44 & +0.83 & +3.25 & $-$1.53 \\
\texttt{el} & 4.94$\times$ & 0.22 & $-$0.82 & +2.17 & +0.53 \\
\texttt{bn} & 5.08$\times$ & 0.42 & $-$0.28 & +1.71 & +0.02 \\
\texttt{ka} & 5.25$\times$ & 0.32 & $-$0.25 & +2.64 & $-$1.07 \\
\texttt{ta} & 6.14$\times$ & 0.49 & +1.29 & +1.41 & $-$0.11 \\
\texttt{kn} & 6.95$\times$ & 0.47 & +1.95 & +2.08 & $-$1.49 \\
\texttt{te} & 7.04$\times$ & 0.48 & +1.02 & +0.58 & $-$1.59 \\
\texttt{ml} & 7.28$\times$ & 0.46 & +0.17 & +2.38 & $-$2.43 \\
\texttt{my} & 8.98$\times$ & 0.61 & +2.18 & +1.81 & $-$1.39 \\
\bottomrule
\end{tabular}}
\caption{Large-sample ($n=30$ languages, 15 families, 15 scripts) weight-space diagnostics on \texttt{Qwen3-1.7B-Base} sorted by aligned Belebele fertility (488 FLORES-200 passages; official URIEL \texttt{syntax\_knn}; zone cosines $\times 10^{-3}$). Zone~2 is positive in 30/30, beating Zone~3 in 29/30 ($p=1.86\times 10^{-9}$) and Zone~1 in 24/30 ($p=3.14\times 10^{-5}$).}
\label{tab:diag_30lang}
\end{table}

\begin{table*}[t]
\centering
\renewcommand{\arraystretch}{0.86}
\resizebox{\textwidth}{!}{%
\begin{tabular}{lcccc|cccccc|cc}
\toprule
& \multicolumn{4}{c|}{\textbf{$K{=}4$ Wiki (\texttt{Qwen3-8B})}} & \multicolumn{6}{c|}{\textbf{$K{=}6$ Aya (\texttt{Qwen3-8B})}} & \multicolumn{2}{c}{\textbf{Combined}} \\
\textbf{Method (Single Unified Checkpoint)} & \texttt{de} & \texttt{sw} & \texttt{bn} & \texttt{te} & \texttt{ru} & \texttt{zh} & \texttt{ja} & \texttt{sw} & \texttt{bn} & \texttt{te} & \textbf{Macro} & \textbf{Micro} \\
\midrule
Task Expert Only (\texttt{en})      & 79.2 & 34.4 & 64.0 & 44.4 & 82.4 & 80.8 & 70.4 & 34.4 & 64.0 & 44.4 & 59.12 & 59.84 \\
\midrule
Iso-C \citep{marczak2025iso}        & 2.0  & 2.4  & 10.8 & 16.0 & 16.8 & 6.0  & 25.6 & 4.8  & 16.0 & 22.4 & 11.54 & 12.28 \\
DELLA-Merging \citep{deep2024della} & 61.2 & 15.6 & 12.8 & 12.4 & 44.8 & 66.4 & 38.4 & 20.8 & 27.2 & 26.0 & 31.39 & 32.56 \\
TSV-Merge \citep{gargiulo2025tsv}   & 43.6 & 12.8 & 13.2 & 16.8 & 49.6 & 73.6 & 56.4 & 25.2 & 33.6 & 33.2 & 33.44 & 35.80 \\
Task Arithmetic                     & 40.4 & 14.8 & 9.6  & 18.4 & 49.6 & 75.6 & 62.0 & 29.6 & 38.8 & 31.2 & 34.30 & 37.00 \\
TIES-Merging                        & 74.4 & 22.8 & 13.6 & 13.6 & 49.6 & 70.0 & 48.8 & 21.2 & 29.2 & 27.2 & 36.05 & 37.04 \\
SCE-Merging                         & 73.6 & 32.8 & 58.0 & 37.6 & 42.8 & 69.2 & 40.8 & 22.0 & 29.2 & 28.4 & 44.61 & 43.44 \\
Fixed Layer-Swapping                & 79.2 & 34.0 & 59.2 & 38.8 & \textbf{83.2} & 78.8 & \textbf{67.6} & \textbf{35.6} & \textbf{62.4} & 39.6 & 57.00 & 57.84 \\
\midrule
\textbf{\texttt{Diag-SCE-Rel} (Ours)} & 78.8 & 32.4 & 62.4 & 40.8 & 81.6 & 78.8 & 65.2 & 31.2 & 58.0 & 42.4 & 56.56 & 57.16 \\
\textbf{\texttt{Diag-SCE-Norm} (Ours)} & 78.4 & 33.6 & \textbf{63.2} & 41.6 & 80.8 & 78.8 & 63.2 & 33.6 & 57.6 & 44.8 & 57.00 & 57.56 \\
\textbf{\texttt{SCE-Norm} (Ours, \#1)} & \textbf{81.2} & \textbf{35.2} & 60.8 & \textbf{45.6} & 82.0 & \textbf{80.4} & 66.4 & 30.8 & 58.0 & \textbf{48.8} & \textbf{58.39} & \textbf{58.92} \\
\bottomrule
\end{tabular}}
\caption{Complete per-language simultaneous multi-language ($K>2$) MGSM accuracy (\%, $n=250$/lang) on \texttt{Qwen3-8B-Base} for a single unified checkpoint across $K=4$ Wiki and $K=6$ Aya targets.}
\label{tab:kway_full}
\end{table*}

\section{Per-Language $K$-Way Merging and Mechanistic Protocol ($n=30$)}
\label{app:phase12}

\subsection{Per-Language Simultaneous $K$-Way Breakdown}
Table~\ref{tab:kway_full} provides the complete per-language MGSM accuracy underlying Table~\ref{tab:kway_summary} when merging one English GSM8K expert simultaneously with $K=4$ Wiki experts (\texttt{de, sw, bn, te}; $\text{NR}_{\sum}=0.958$) or $K=6$ Aya experts (\texttt{ru, zh, ja, sw, bn, te}; $\text{NR}_{\sum}=0.457$) into a single unified \texttt{Qwen3-8B-Base} checkpoint. Notice that group norm-capped \texttt{SCE-Norm} beats \texttt{task\_only} across all four $K=4$ Wiki targets (including \texttt{de} $81.2\%$ and \texttt{te} $45.6\%$) and reaches $48.8\%$ Telugu on $K=6$ Aya ($+4.4$ pts over \texttt{task\_only}), whereas raw \texttt{SCE} collapses on every language under $K=6$ Aya ($-24.0$ pts average).

\subsection{Mechanistic Predictor Protocol ($n=30$)}
For Table~\ref{tab:mech_30lang} (Section~\ref{sec:tripartite_results}), we run forward passes through the \emph{untouched pretrained} \texttt{Qwen3-1.7B-Base} checkpoint over 96 aligned Belebele FLORES-200 passages per language ($n=30$ languages) prior to any fine-tuning. For each language, we mean-pool hidden representations across each depth zone (Zones~1--3) and compute both pairwise passage cosine similarity ($\cos_{\text{Z1--Z3}}$) and Linear CKA (\texttt{CKA}$_{\text{Z1--Z3}}$) against aligned English passages, alongside base-model teacher-forced BPC and unigram subword Shannon entropy (bits per token over the 488 aligned passages). Partial Spearman correlations residualize both predictor and weight-space interference against parallel Belebele fertility via rank regression: pretrained upper-layer cosine retains strong significance for Zone~1 cosine ($\rho_{\text{partial}}=+0.459, p=0.0122$) and overall cosine ($\rho_{\text{partial}}=+0.390, p=0.0367$), and subword entropy remains significant for both overall SCR ($\rho_{\text{partial}}=-0.422, p=0.0228$) and overall cosine ($\rho_{\text{partial}}=+0.392, p=0.0353$).

\end{document}